\documentclass[11pt]{article}
\usepackage[letterpaper,margin=0.95in]{geometry}
\usepackage[T1]{fontenc}
\usepackage{lmodern,microtype}
\usepackage{amsmath,amssymb,amsfonts,bm}
\usepackage{graphicx,booktabs,multirow,array,placeins}
\usepackage[round,authoryear]{natbib}
\usepackage[hidelinks]{hyperref}
\usepackage{url}
\title{The Hidden Adapter: Transductive Standardisation in Time Series Domain Adaptation}
\author{Simhaa T T\\[3pt]
\small Department of Electrical and Electronics Engineering\\
\small Sri Sivasubramaniya Nadar College of Engineering\\
\small Kalavakkam, Tamil Nadu, India}
\date{}
\hypersetup{pdftitle={The Hidden Adapter: Transductive Standardisation in Time Series Domain Adaptation},pdfauthor={Simhaa T T},pdfkeywords={Time series classification, domain adaptation, standardisation, evaluation protocols, test-time adaptation}}

\begin{document}
\maketitle

\begin{abstract}
A classifier trained on time series from one person, device or operating condition often performs worse on another. Domain adaptation addresses this problem, but its measured benefit depends on how the input data are prepared. This study examines a preprocessing convention in the released AdaTime benchmark and related implementations: each test file is standardised using its own mean and standard deviation. These statistics use the entire unlabelled test set, even when the model is trained only on source data. Changing only the input statistics raises mean macro-F1 (the class-averaged F1 score) by 4.8--15.0 points across four datasets. Conversely, replacing test statistics with source training statistics reduces scores by 6.1--14.8 points, averaged over four adaptation methods per dataset. Calibration on a separate unlabelled target split produces mean scores close to those obtained with the complete test set. Random offset augmentation during training also reduces the performance gap on activity recognition, but not on bearing fault diagnosis. In controlled online experiments, batch normalisation-based adaptation performs poorly when successive windows belong to the same class. These results support reporting preprocessing, calibration and model adaptation separately, with explicit statements of which target samples are available at inference.
\end{abstract}
\noindent\small\textbf{Code and results:} \url{https://github.com/Simhaatt/domain-adaption} (release v1.0.0). Archive DOI: \href{https://doi.org/10.5281/zenodo.24744534}{\nolinkurl{10.5281/zenodo.24744534}}.\par\normalsize
\par\normalsize

\section{Introduction}
\label{sec:introduction}
A wearable sensor classifier trained to recognise walking and sitting from one person's recordings may fail on another person's recordings. The same activity can produce different signals because of sensor placement, movement patterns or device characteristics. A similar problem arises when a bearing fault classifier is transferred to a new operating condition. Domain adaptation aims to transfer a classifier from a labelled \emph{source} domain to an unlabelled \emph{target} domain without collecting new labels \citep{ganin2016dann,ragab2023adatime}.

A classifier usually receives sensor measurements after preprocessing. One common operation, standardisation, subtracts a mean and divides by a standard deviation. If two sensors differ mainly in offset or scale, estimating these statistics separately for each sensor can reduce the difference before any model adaptation takes place. The question is which measurements are used to estimate those statistics. A wearable device making a prediction now can use a stored source mean, but cannot use the mean of an entire recording that has not yet been collected.

\begin{figure}[t]
        \centering
        \includegraphics[width=\linewidth]
        {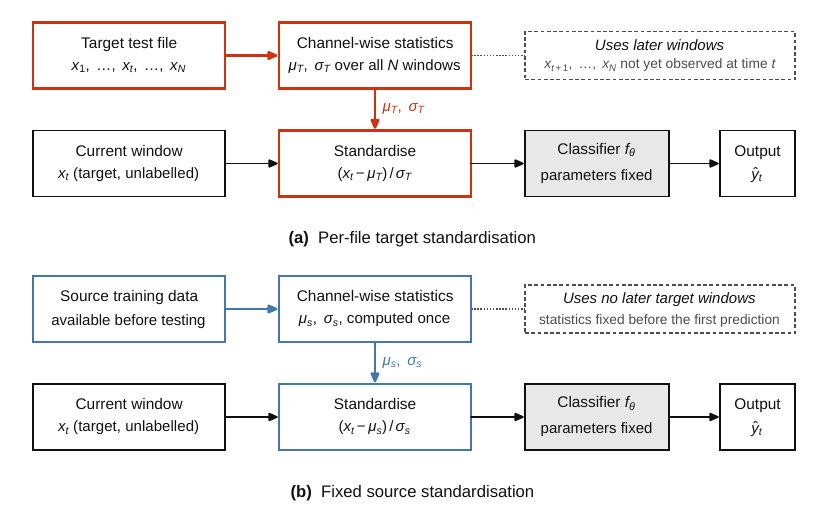}
        \caption{Prediction of the same target window under two input standardisation protocols. Panel (a) estimates the test mean and standard deviation $\mu_T,\sigma_T$ from the entire test file, including windows not yet observed at inference. Panel (b) uses $\mu_s,\sigma_s$ computed once from source training data. The classifier parameters are unchanged.}
    \label{fig:pipeline}
    \end{figure}

The released AdaTime benchmark \citep{ragab2023adatime} computes channel-wise statistics separately for every loaded file, including the target test file. The source-free adaptation implementations MAPU and TemSR use the same convention \citep{ragab2023mapu,wang2024temsr}. Figure~\ref{fig:pipeline} illustrates why this matters. Even a classifier trained only on source data receives target information through input standardisation. This is acceptable when an evaluation states that all unlabelled test inputs are available in advance. It is not equivalent to predicting each window as it arrives.

Prior work on domain adaptation evaluation has examined the use of target labels for hyperparameter selection \citep{ericsson2023better,musgrave2021reality,lalou2025skada}. The present study examines a different source of target information that requires no target labels. It measures the performance contribution of target-dependent preprocessing and tests whether it can be replaced with statistics available before or during prediction.

The investigation covers five classification datasets, an additional cross-device setting, 12 unsupervised domain adaptation methods, five source-free methods and eight published test-time adaptation methods (including test-time batch normalisation and TENT). The backbone experiments compare three network architectures, and the main preprocessing comparisons use 30 pairs per activity dataset and 12 for FD. The main contributions are:
\begin{itemize}
\item An audit of the released AdaTime loader, its history, related codebases and preprocessing already embedded in distributed datasets.
\item Paired experiments that separate the effect of input standardisation from model adaptation. Across four datasets, the same source-only model gains 4.8--15.0 macro-F1 points from test statistics; benchmark-trained adaptation models lose 6.1--14.8 points on average when these statistics are removed at inference.
\item A comparison of alternatives that do not need future test samples, including calibration, retraining with source statistics and offset augmentation.
\item Controlled online experiments showing how sample order and stream length affect adaptation, together with reporting recommendations that make target information access explicit.
\end{itemize}

\section{Background and information availability}
\label{sec:background}
\subsection{Adaptation settings}
\label{sec:domain_adaptation}
A window is a short sequence of measurements used as one classifier input. A time series window $X\in\mathbb{R}^{C\times L}$ contains $C$ sensor channels and $L$ time steps. The source training set consists of labelled windows $(X_i^s,y_i^s)$; target windows $X_j^t$ have the same $K$ possible classes, but their distribution may differ. Unsupervised domain adaptation (UDA) uses labelled source and unlabelled target training data. Source-free domain adaptation uses a previously trained source model and unlabelled target data, without the original source training samples \citep{liang2020shot,ragab2023mapu}. Test-time adaptation (TTA) changes the prediction procedure using target samples encountered during inference \citep{wang2021tent,zhao2023pitfalls}. A source-only classifier learns its parameters from source data and provides the no-adaptation baseline.

\subsection{Why standardisation can act as adaptation}
\label{sec:standardisation}
For each channel $c$, a measurement $x_{c,\ell}$ at time step $\ell$ is standardised as
\begin{equation}
    z_{c,\ell}
    =
    \frac{x_{c,\ell}-\mu_c}{\sigma_c},
    \label{eq:standardisation}
\end{equation}
where $\mu_c$ and $\sigma_c>0$ are the channel mean and standard deviation. In a simple example, the same movement produces a target signal that is twice as large as the source signal and has a constant offset. More generally, consider a change in gain and offset (an affine shift) in one channel,
\begin{equation}
    x^t = a x^s + b,
    \qquad a > 0,
    \label{eq:affine_shift}
\end{equation}
where $a$ is the gain and $b$ is the offset. If the target distribution differs from the source only by this transformation, its mean and standard deviation satisfy
\begin{equation}
    \mu_T = a\mu_s+b,
    \qquad
    \sigma_T = a\sigma_s.
    \label{eq:target_moments}
\end{equation}
Using the test mean and standard deviation cancels the shift:
\begin{equation}
\begin{aligned}
    z^t
    &=
    \frac{x^t-\mu_T}{\sigma_T} \\
    &=
    \frac{ax^s+b-(a\mu_s+b)}{a\sigma_s} \\
    &=
    \frac{x^s-\mu_s}{\sigma_s}
    =
    z^s.
\end{aligned}
\label{eq:target_cancellation}
\end{equation}
In contrast, using the source mean and standard deviation on the target gives
\begin{equation}
    z^t
    =
    az^s+
    \frac{(a-1)\mu_s+b}{\sigma_s}.
    \label{eq:source_standardisation}
\end{equation}
The two protocols therefore present different inputs to the same classifier. Target standardisation can remove a positive gain and constant offset without changing any network parameters. The example assumes that only the gain and offset change; it does not explain every form of domain shift.

There is also a limitation. A signal's mean depends on which classes are present:
\begin{equation}
    \mu
    =
    \sum_{k=1}^{K}\pi_k m_k,
    \label{eq:class_mixture}
\end{equation}
Here $\pi_k$ is the proportion of class $k$ and $m_k$ is its conditional mean. A recording containing only walking can have different statistics from a recording containing walking, sitting and standing, even if both use the same sensor. Estimating statistics from a single activity can remove differences that help distinguish that activity. This motivates the stream experiments in Section~\ref{sec:tta}.

\subsection{Information available at inference}
\label{sec:information_ladder}
Table~\ref{tab:information_ladder} orders preprocessing and inference settings by the target information they require. Level 0 uses no target measurements beyond the input being classified; Level 1 estimates statistics within that input; Level 2 uses the stream observed so far; Level 3 uses the complete test set; Level 4 uses target labels for an oracle comparison.
\begin{table}[t]
    \centering
    \caption{Information available during prediction and
    adaptation. The levels distinguish access to source
    statistics, individual target windows, observed
    target streams, complete target test sets and
    target labels.}
    \label{tab:information_ladder}
    \small
    \begin{tabular}{clp{6.5cm}}
        \toprule
        Level & Available information & Example \\
        \midrule
        0 & Source statistics
          & Standardisation using source training
            statistics. \\

        1 & Current target window
          & Per-window mean and variance
            standardisation. \\

        2 & Observed target stream
          & Running statistics and online
            test-time adaptation. \\

        3 & Complete target test set
          & Standardisation using statistics computed
            from the entire test set before prediction. \\

        4 & Target labels
          & Label-informed oracle methods used
            for diagnostic comparisons. \\
        \bottomrule
    \end{tabular}
\end{table}
Calibration is treated separately because it uses a prior unlabelled target recording rather than future test samples. The levels describe preprocessing and inference, not restrictions on the unlabelled target training data permitted during conventional UDA.

\section{Audit of existing implementations}
\label{sec:hidden_adapter}
\subsection{AdaTime data loader}
\label{sec:loader}
The inspected AdaTime data loader (\path{dataloader/dataloader.py}) contains the following operation in the \texttt{Load\_Dataset} class:
\begin{quote}\small
\begin{verbatim}
if dataset_configs.normalize:
    data_mean = torch.mean(x_data, dim=(0, 2))
    data_std = torch.std(x_data, dim=(0, 2))
    self.transform = transforms.Normalize(
        mean=data_mean, std=data_std)
\end{verbatim}
\end{quote}
The input tensor is arranged as windows, channels and time steps. Dimensions 0 and 2 are reduced, so each channel's mean and standard deviation are computed over every window and time step in the loaded file. Source training, target training and target test files are loaded separately. With normalisation enabled, the target test file therefore supplies its own statistics (Level 3 in Table~\ref{tab:information_ladder}).

\subsection{Implementation history and scope}
\label{sec:code_history}
The initial AdaTime loader of 17 March 2022 used mean zero and standard deviation one, leaving stored inputs unchanged. The update of 14 March 2023 introduced per-file statistics. This history identifies when the operation entered the released code; it does not establish which version produced the published benchmark scores.
\begin{table}[t]
    \centering
    \caption{Changes to the standardisation procedure
    in the AdaTime data loader. The earlier implementation
    leaves the stored measurements unchanged, whereas the
    later implementation estimates statistics independently
    for each file.}
    \label{tab:loader_history}
    \small
    \begin{tabular}{lp{0.68\linewidth}}
        \toprule
        Date & Standardisation procedure \\
        \midrule
        17 Mar 2022

        & Fixed mean of zero and standard deviation
          of one. \\

        14 Mar 2023

        & Channel-wise statistics computed from
          each loaded file. \\
        \bottomrule
    \end{tabular}
\end{table}

\subsection{Related codebases}
\label{sec:codebase_audit}
The same operation occurs in MAPU and TemSR. Other repositories use different input preparation, as Table~\ref{tab:codebase_audit} records. For example, the UDA-4-TSC benchmark uses per-window standardisation for selected datasets \citep{ismailfawaz2025benchmark}, which does not require future windows.
\begin{table}[t]
    \centering
    \caption{Input preprocessing in the inspected
    time series adaptation codebases. The information
    level refers to the preprocessing operation,
    rather than the adaptation algorithm. A dash
    indicates that the pipeline cannot be assigned
    a level from the inspected implementation.}
    \label{tab:codebase_audit}
    \small
    \begin{tabular}{
        p{0.30\linewidth}
        p{0.52\linewidth}
        c}
        \toprule
        Implementation & Preprocessing & Level \\
        \midrule

        AdaTime\newline\texttt{2d9be6b}\newline\citep{ragab2023adatime}

        & Per-file standardisation
        & 3 \\

        MAPU\newline\texttt{97e0993}\newline\citep{ragab2023mapu}

        & Per-file standardisation
        & 3 \\

        TemSR\newline\texttt{21e1433}\newline\citep{wang2024temsr}

        & Per-file standardisation
        & 3 \\

        Raincoat\newline\texttt{624795a}\newline\citep{he2023raincoat}

        & Inputs as stored
        & $0^{\dagger}$ \\

        SLARDA\newline\texttt{c0bf93c}\newline\citep{ragab2022slarda}

        & Inputs as stored
        & $0^{\dagger}$ \\

        CoTMix\newline\texttt{c4cbed4}\newline\citep{eldele2024cotmix}

        & Inputs as stored
        & $0^{\dagger}$ \\

        CLUDA\newline\texttt{60e0b10}\newline\citep{ozyurt2022cluda}

        & Independent preprocessing pipeline
        & -- \\

        UDA-4-TSC\newline\texttt{c402cfc}\newline\citep{ismailfawaz2025benchmark}

        & Per-window standardisation or no
          standardisation, depending on the dataset
        & 0/1 \\

        DeepTransferEEG\newline\texttt{603e30d}\newline\citep{deeptransfereeg}

        & Offline or online Euclidean alignment
        & 3/2 \\

        DIVERSIFY\newline\texttt{31580cd}\newline\citep{lu2023diversify}

        & Preprocessed files with unavailable
          preprocessing procedure
        & -- \\

        HAROOD\newline\texttt{3c2ce00}\newline\citep{lu2025harood}

        & Preprocessed files with unavailable
          preprocessing procedure
        & -- \\

        \bottomrule
    \end{tabular}

    \vspace{2pt}
    \parbox{\linewidth}{\footnotesize
    $^{\dagger}$ Level 0 applies when the stored inputs
    have not already undergone target-dependent
    preprocessing.}
\end{table}

\subsection{Standardisation already present in stored data}
\label{sec:stored_standardisation}
The distributed HHAR and WISDM files have already been standardised per subject. Disabling the loader's operation does not undo this earlier transformation. Both datasets were reconstructed from raw sensor recordings to retain offsets and scales. Reapplying subject-level standardisation reproduces all nine HHAR subject files with maximum absolute difference $3\times10^{-7}$, and exactly reproduces 17 of the 19 WISDM subject files. Appendix~\ref{app:reconstruction} describes the available checks. The experiments use the reconstructed measurements under each compared protocol.

\section{Experimental setup}
\label{sec:setup}
\subsection{Datasets and domain pairs}
\label{sec:datasets}
The three human activity recognition datasets are UCI Human Activity Recognition (UCIHAR), Heterogeneity Human Activity Recognition (HHAR), and Wireless Sensor Data Mining (WISDM) \citep{anguita2013ucihar,stisen2015hhar,kwapisz2011wisdm}. Each person is a domain. The bearing fault diagnosis dataset (FD) uses operating conditions as domains \citep{lessmeier2016bearing}. Sleep-EDF uses subjects as domains for sleep stage classification \citep{kemp2000sleep,goldberger2000physionet}. A separate HHAR setting compares four phone models using recordings from the same nine people.

\begin{table}[t]
    \centering
    \caption{Datasets and domain pairs used in the
    experiments. $C$ and $L$ denote the number of
    channels and time steps per input window.
    The additional pairs are used for the source-only comparisons and the four-method UDA experiments.}
    \label{tab:datasets}
    \small
    \begin{tabular}{llcccc}
        \toprule
        Dataset & Domain & $C \times L$ & Classes
        & Original pairs & Larger pair set \\
        \midrule
        UCIHAR
        & Subject & $9 \times 128$ & 6 & 10 & 30 \\
        HHAR
        & Subject & $3 \times 128$ & 6 & 10 & 30 \\
        WISDM
        & Subject & $3 \times 128$ & 6 & 10 & 30 \\
        FD
        & Condition & $1 \times 5120$ & 3 & 10 & 12 \\
        Sleep-EDF
        & Subject & $1 \times 3000$ & 5 & 10 & -- \\
        HHAR-device
        & Device & $3 \times 128$ & 6 & 12 & -- \\
        \bottomrule
    \end{tabular}
\end{table}
Each ordered source-to-target pair represents one transfer experiment. The original evaluation uses the 10 AdaTime pairs per dataset. The source-only and four-method UDA comparisons extend these to 30 pairs for each activity dataset and all 12 ordered pairs for FD, keeping the original pairs and sampling additional pairs with seed 2027. The cross-device setting uses 12 ordered pairs. Appendix~\ref{app:datasets} lists the original pair identifiers and data provenance.

\subsection{Which statistics are used?}
\label{sec:evaluation_protocols}
The three main input standardisation protocols are:
\begin{itemize}
\item Source statistics (\texttt{src}): estimate means and standard deviations from source training data, then keep them fixed for all inputs.
\item Test statistics (\texttt{own} at inference): estimate statistics separately for each file, including the target test file, as in the released AdaTime loader.
\item Calibration statistics (\texttt{cal}): estimate statistics from the separate unlabelled target training split and keep them fixed throughout testing.
\end{itemize}
The distinction between training and inference is central to the experiments. For a source-only model, changing \texttt{src} to \texttt{own} at inference changes only the input transformation. For a benchmark-trained adaptation model, the same comparison tests dependence on test statistics. Training again with \texttt{src} tests whether consistent preprocessing reduces that dependence. Table~\ref{tab:evaluation_protocols} lists these combinations. Per-window mean subtraction (\texttt{wmean}) and full standardisation (\texttt{wstd}) are additional comparisons that use only the current window.
\begin{table}[t]
    \centering
    \caption{Standardisation protocols used during
    training and inference. Calibration changes only
    the inference statistics of a model trained under
    the benchmark protocol.}
    \label{tab:evaluation_protocols}
    \small
    \begin{tabular}{
        p{0.29\linewidth}
        p{0.27\linewidth}
        p{0.30\linewidth}}
        \toprule
        Evaluation setting
        & Training protocol
        & Target inference statistics \\
        \midrule

        No adaptation, source statistics
        & Source statistics
        & Source training split \\

        No adaptation, test statistics
        & Source statistics
        & Target test split \\

        Benchmark adaptation
        & Per-file statistics
        & Target test split \\

        Benchmark model, source statistics at inference
        & Per-file statistics
        & Source training split \\

        Benchmark model, calibration statistics
        & Per-file statistics
        & Target training split \\

        Trained and tested with source statistics
        & Source statistics
        & Source training split \\

        Training with source statistics and augmentation
        & Source statistics and augmentation
        & Source training split \\

        \bottomrule
    \end{tabular}
\end{table}

\subsection{Methods, training and hyperparameters}
\label{sec:methods_training}
The 12 UDA methods, using AdaTime's implementations, are the domain-adversarial neural network (DANN) \citep{ganin2016dann}, Deep CORAL \citep{sun2016coral}, CoDATS \citep{wilson2020codats}, CoTMix \citep{eldele2024cotmix}, MMDA \citep{rahman2019mmda}, DDC \citep{tzeng2014ddc}, HoMM \citep{chen2020homm}, DSAN \citep{zhu2021dsan}, AdvSKM \citep{liu2021advskm}, DIRT-T \citep{shu2018dirt}, CDAN \citep{long2018cdan} and SASA \citep{cai2020sasa}. The source-free methods are SHOT \citep{liang2020shot}, NRC \citep{yang2021nrc}, AaD \citep{yang2022aad}, MAPU \citep{ragab2023mapu} and TemSR \citep{wang2024temsr}. The primary architecture is AdaTime's one-dimensional convolutional neural network (CNN); the backbone comparisons also use ResNet18 \citep{he2015resnet} and a temporal convolutional network (TCN) \citep{bai2018tcn}.

The primary CNN experiments use 40 epochs, weight decay $10^{-4}$, and batch size 32 (128 for Sleep-EDF), with method-specific default learning rates. The initial comparisons use three or five seeds depending on the experiment; the 30-pair evaluation (12 for FD) and main TTA experiments use five seeds. Source-free comparisons use five pairs and three seeds. Appendix~\ref{app:implementation} records coverage and implementation details.

A separate tuning check for DANN and CoTMix selects from nine configurations per protocol: learning-rate multipliers $\{0.5,1,2\}$ and adaptation-loss multipliers $\{0.3,1,3\}$. Selection uses the highest mean target macro-F1 and thus uses target labels. It is an optimistic sensitivity check, not a deployable selection rule.

\subsection{Training-time augmentation}
\label{sec:augmentation}
An alternative to estimating target statistics is to expose the model to plausible changes in signal scale and offset during training. For each window and channel in units obtained using source statistics, apply
\begin{equation}
    z' = S_{\mathrm{gain}}^{u}z
         + vS_{\mathrm{shift}},
    \qquad
    u,v \sim \mathcal{U}(-1,1),
    \label{eq:augmentation}
\end{equation}
The two random draws $u$ and $v$ are uniform on $[-1,1]$. The transformation is constant across the time steps of that channel. In the shift-only setting $S_{\mathrm{gain}}=1$ and $S_{\mathrm{shift}}=1$, so only a random constant is added. Appendix~\ref{app:implementation} lists the evaluated settings. Inference uses source statistics and no augmentation.

\subsection{Online stream construction}
\label{sec:stream_protocol}
Three synthetic orders control the class composition of consecutive windows: random shuffling (\texttt{iid}), one class at a time (\texttt{sorted}), and clumped but mixed classes using a Dirichlet distribution over 20 time segments ($\alpha=0.1$ or 1). These are stress tests, not reconstructions of real recording chronology. Labels determine the order and evaluation score but are not passed to the adaptation method, except in named oracle experiments.

The short-stream experiments use batches of 1, 16 or 64 windows; the long-stream comparison uses 16. The short stream contains target test windows; the long stream contains target training and test windows, with only test windows counted in macro-F1. The compared methods are test-time batch normalisation (BN), TENT, UnMix-TNS, NOTE, RoTTA, SAR, TRIBE and the independent ACCUP reimplementation \citep{nado2020prediction,wang2021tent,tomar2024unmix,gong2022note,yuan2023rotta,niu2023sar,su2024tribe,gong2025accup}. No adaptation and simple input-only corrections provide baselines. Appendix~\ref{app:tta_implementations} records changes made when porting the methods to time series.

\subsection{Metrics and statistical comparisons}
\label{sec:statistics}
Macro-F1 gives every class equal weight, regardless of the number of test examples in that class. Scores are reported on a 0--100 scale; differences are macro-F1 points.
\begin{equation}
    F_{\mathrm{macro}}
    =
    \frac{100}{K}
    \sum_{k=1}^{K}
    \frac{2TP_k}{2TP_k+FP_k+FN_k},
    \label{eq:macro_f1}
\end{equation}
Here $TP_k$, $FP_k$ and $FN_k$ are true positives, false positives and false negatives for class $k$. F1 balances precision and recall: a high score requires both few false positives and few missed examples. Let $F_0$ be the mean score of a source-only classifier with source statistics, $F_{\mathrm{own}}$ its score with test statistics, and $F_m$ the mean benchmark score of adaptation method $m$. The fraction of the gain associated with target standardisation is
\begin{equation}
    R_m =
    100
    \frac{F_{\mathrm{own}}-F_0}
         {F_m-F_0}.
    \label{eq:gain_share}
\end{equation}
The ratio is reported only when $F_m-F_0\geq3$ points. A value above 100\% means the source-only model with target statistics scores higher than the adapted benchmark model, not that accuracy exceeds 100\%.

Let $F_m^{a,b}$ denote the mean score with training protocol $a$ and inference protocol $b$. Two additional comparisons measure the change when inference alone is switched to source statistics and when training is also switched:
\begin{equation}
    \Delta_{\mathrm{dep}} =
    F_m^{\mathrm{own,src}}
    -
    F_m^{\mathrm{own,own}},
    \label{eq:deployment_loss}
\end{equation}
\begin{equation}
    \Delta_{\mathrm{train}} =
    F_m^{\mathrm{src,src}}
    -
    F_m^{\mathrm{own,own}}.
    \label{eq:training_cost}
\end{equation}
Negative differences mean lower scores than the benchmark protocol. Scores are averaged over seeds within each pair before averaging over pairs. Paired sign-flip permutation tests use all sign assignments for up to 12 pairs and 20,000 random assignments for larger sets. Intervals are 95\% $t$-intervals over paired differences. Holm correction \citep{holm1979multiple} accounts for multiple tests within each stated set of tests. Pooled results first average method differences within each pair. Appendix~\ref{app:statistics} describes the tests and their assumptions.

\section{Effect of standardisation using test statistics}
\label{sec:results}
\subsection{Changing only the input statistics}
\label{sec:standardisation_effect}
\begin{figure}[t]
        \centering
        \includegraphics[width=\linewidth]
        {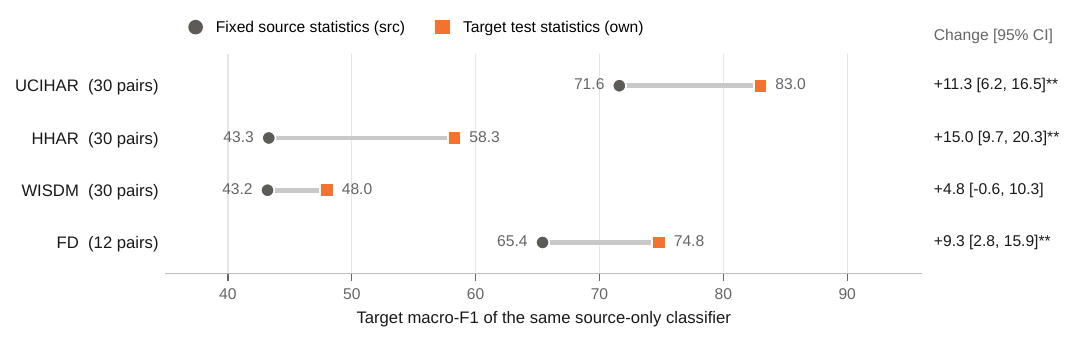}
        \caption{Input standardisation without model adaptation. The same source-only classifier uses source statistics (circles, \texttt{src}) or test statistics (squares, \texttt{own}). Right: mean paired change with 95\% confidence interval (CI). Double asterisks indicate Holm-adjusted $p<0.05$ across four datasets. Results use 30 pairs per activity dataset, 12 for FD, and five seeds.}
    \label{fig:source_only}
    \end{figure}

Figure~\ref{fig:source_only} compares the same source-only classifier under source and test statistics. On UCIHAR, macro-F1 rises from 71.6 to 83.0; on HHAR it rises from 43.3 to 58.3. The mean paired gains on UCIHAR, HHAR, WISDM and FD are 11.3, 15.0, 4.8 and 9.3 points. The paired tests remain below $p=0.05$ after Holm correction on all except WISDM, whose 95\% interval is $[-0.6,10.3]$. Table~\ref{tab:source_only_results} gives the numeric results.
Sleep-EDF serves as a negative control for the observed preprocessing benefit: in the earlier 10-pair comparison, its score changes from 57.8 to 57.0, and the cross-device HHAR comparison changes from 89.0 to 90.6. The preprocessing benefit is therefore dataset-dependent, rather than a property of every sensor classification task.

\subsection{How much of the gain comes from preprocessing?}
\label{sec:gain_share}
The total difference between an adapted benchmark model and the no-adaptation baseline using source statistics can be written as
\begin{equation}
    F_m-F_0
    =
    \underbrace{F_{\mathrm{own}}-F_0}
    _{\text{Gain from standardisation}}
    +
    \underbrace{F_m-F_{\mathrm{own}}}
    _{\text{Additional benchmark gain}},
    \label{eq:gain_decomposition}
\end{equation}
The first term is the gain available without model adaptation. The second is the additional gain over the baseline that already receives test statistics.

\begin{figure}[t]
        \centering
        \includegraphics[width=\linewidth]
        {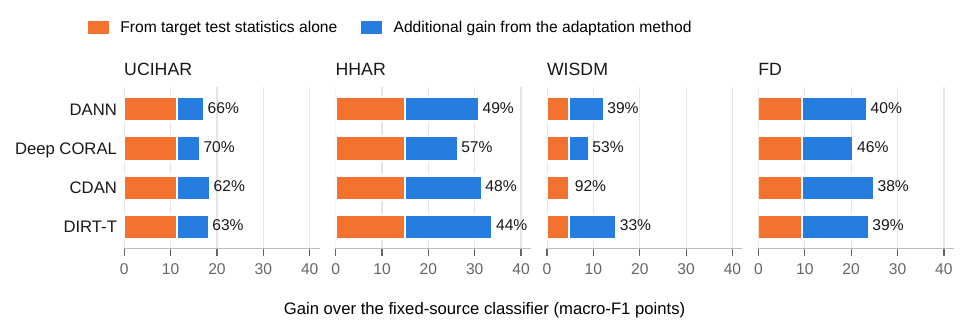}
        \caption{Decomposition of each method's gain over no adaptation with source statistics (Equation~\ref{eq:gain_decomposition}). Orange: gain from test statistics alone, shared by all methods within a dataset. Blue: additional gain from model adaptation. Percentages give the orange share (Equation~\ref{eq:gain_share}). Results use 30 pairs per activity dataset, 12 for FD, and five seeds.}
    \label{fig:gain_share}
    \end{figure}

For example, DANN scores 88.8 on UCIHAR against the score without adaptation using source statistics of 71.6. The source-only model with test statistics scores 83.0. About two-thirds of the total gain is already obtained by changing the input transformation. Figure~\ref{fig:gain_share} shows both terms of Equation~\ref{eq:gain_decomposition}, with the percentage from Equation~\ref{eq:gain_share} beside each bar. The shares range from 62--70\% on UCIHAR, 44--57\% on HHAR, 33--92\% on WISDM and 38--46\% on FD (Table~\ref{tab:gain_share}). The original 12-method experiments show a wider range, including values above 100\% for methods with small net gains.

\subsection{Replacing test statistics at inference}
\label{sec:deployment_loss}
A model trained with per-file standardisation may expect inputs that have already been centred and rescaled using target statistics. To test this dependence, the trained parameters are held fixed while only the inference statistics change to \texttt{src}.

\begin{figure}[t]
        \centering
        \includegraphics[width=\linewidth]
        {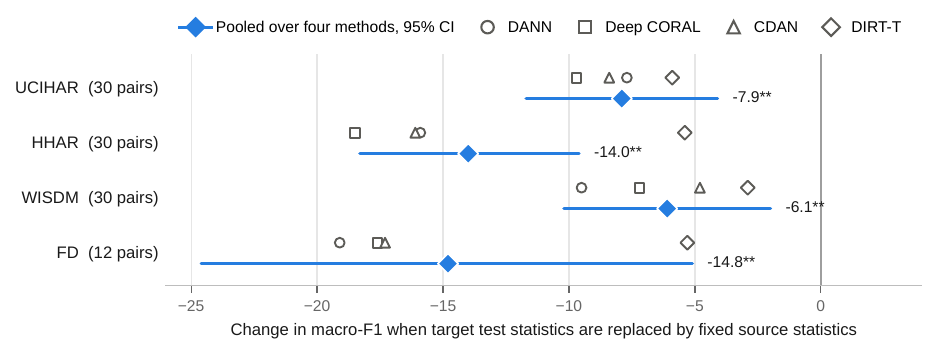}
        \caption{Change in macro-F1 when a benchmark-trained model uses source instead of test statistics at inference. Filled diamonds show mean differences pooled over four methods with 95\% CIs; double asterisks indicate Holm-adjusted $p<0.05$ across datasets. Open markers show individual method means. Results use 30 pairs per activity dataset, 12 for FD, and five seeds.}
    \label{fig:deployment_loss}
    \end{figure}

All 16 dataset-method combinations in the 30-pair evaluation (12 pairs for FD) have lower mean scores. The pooled differences (source minus standardisation using test statistics) are $-7.9$, $-14.0$, $-6.1$ and $-14.8$ points on UCIHAR, HHAR, WISDM and FD, respectively. All four 95\% intervals exclude zero and all paired tests pass Holm correction at $p<0.05$. DIRT-T has the smallest mean loss on each dataset. Figure~\ref{fig:deployment_loss} and Table~\ref{tab:deployment_loss} report the pooled and method-specific results.
Across all 12 methods on the original pairs, the corresponding pooled changes are $-10.8$, $-14.9$, $-8.9$ and $-13.3$ points. The pooled paired sign-flip tests reach $p<0.05$ before correction on UCIHAR and after Holm correction on HHAR and FD; the WISDM comparison does not reach this threshold. In contrast, Sleep-EDF changes by $+0.6$ points across 12 methods and cross-device HHAR by $-0.9$ across three methods. The appendix reports all individual scores and retraining comparisons (Appendix~\ref{app:uda_results}).

\subsection{Sensitivity to pairs, architecture and tuning}
\label{sec:sensitivity}
The loss persists on the new pairs: Table~\ref{tab:pair_sensitivity} compares the original and additional pairs. The FD comparison is omitted because only two new pairs exist.
\begin{table}[t]
    \centering
    \caption{Deployment change pooled across four
    adaptation methods on the original and additional
    domain pairs. FD is excluded from this comparison
    because only two additional ordered pairs exist.}
    \label{tab:pair_sensitivity}
    \small
    \begin{tabular}{lcc}
        \toprule
        Dataset & Original 10 pairs & Additional 20 pairs \\
        \midrule
        UCIHAR & $-8.1$  & $-7.8$ \\
        HHAR   & $-13.5$ & $-14.2$ \\
        WISDM  & $-7.8$  & $-5.3$ \\
        \bottomrule
    \end{tabular}
\end{table}
For DANN on UCIHAR, replacing test statistics reduces macro-F1 by 12.1 points with ResNet18 and 10.1 with TCN. On HHAR the losses are 15.4 and 15.6. The effect is not confined to the benchmark CNN (Table~\ref{tab:architecture_results}). After independently tuning DANN and CoTMix, switching only the inference statistics still reduces scores by 6.8--24.2 points across the four datasets (Table~\ref{tab:retuning_results}).

\subsection{Source-free adaptation}
\label{sec:source_free_results}
\begin{figure}[t]
        \centering
        \includegraphics[width=\linewidth]
        {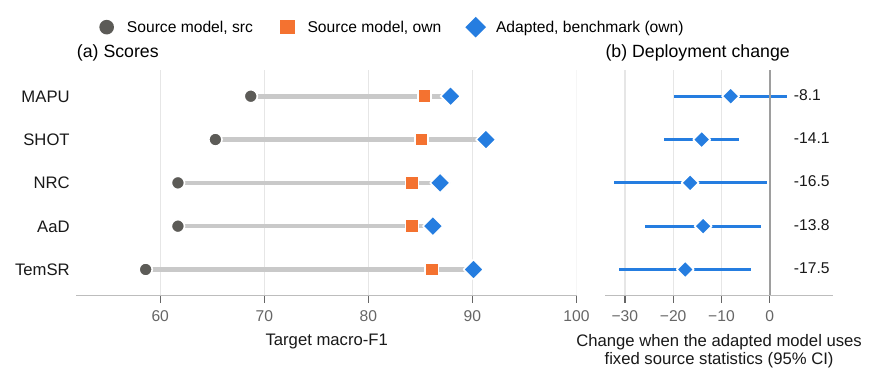}
        \caption{Source-free adaptation on UCIHAR (five pairs, three seeds). (a) Source model with source or test statistics, and the adapted benchmark model. (b) Change when the adapted model uses source statistics at inference, with approximate 95\% $t$-intervals calculated from the reported standard errors.}
    \label{fig:source_free}
    \end{figure}

Source-free adaptation does not require the original source examples, but input preprocessing can still use information from the target test file. The five-method comparison uses five pairs and three seeds per dataset. On UCIHAR, switching the source-only inputs from source to test statistics adds 16.7--27.5 points across the five methods; adaptation adds a further 2.0--6.1 points relative to these baselines using test statistics. Switching the adapted model back to source statistics reduces scores by 8.1--17.5 points (Figure~\ref{fig:source_free}, Table~\ref{tab:source_free_results}). The FD losses range from 11.9 to 16.9 points, whereas Sleep-EDF exhibits smaller changes (Table~\ref{tab:sourcefree_additional}).

\section{Alternatives without future test samples}
\label{sec:alternatives}
\subsection{Calibration on a separate target split}
\label{sec:calibration}
If a user or device can supply a representative unlabelled recording before prediction, that recording can provide the input mean and standard deviation. The calibration experiment uses the target training split as a proxy for this recording. Its statistics are fixed throughout testing, and the test samples do not enter their calculation.

\begin{figure}[t]
        \centering
        \includegraphics[width=\linewidth]
        {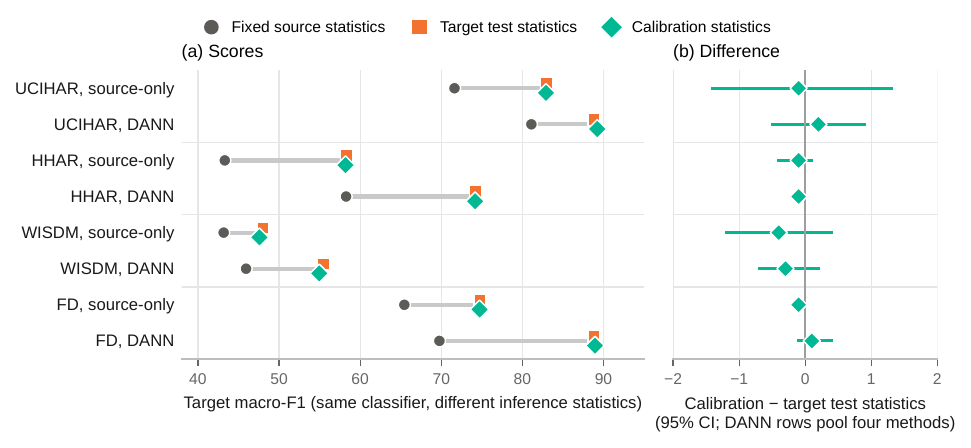}
        \caption{Calibration with statistics from the separate unlabelled target training split. (a) Scores for the source-only classifier and DANN, each evaluated with three sets of inference statistics. (b) Calibration minus test statistics with 95\% CIs. In panel (b), the rows labelled DANN pool DANN, Deep CORAL, CDAN and DIRT-T. Results use 30 pairs per activity dataset, 12 for FD, and five seeds.}
    \label{fig:calibration}
    \end{figure}

Figure~\ref{fig:calibration}(a) compares source, test and calibration statistics for the source-only model and DANN. Panel (b) shows the calibration difference for the source-only model and the pooled four-method comparison. For source-only classifiers, calibration differs from standardisation using test statistics by at most 0.4 points in the four dataset means. Across DANN, Deep CORAL, CDAN and DIRT-T, the pooled differences are $+0.2$, $-0.1$, $-0.3$ and $+0.1$ points. These small observed differences do not establish statistical equivalence. They show that the complete test set was not necessary to obtain close mean scores in these experiments (Table~\ref{tab:calibration_results}).
Calibration requires a prior target recording whose statistics represent the conditions of later predictions. It does not solve the setting in which no prior target recording exists.

\subsection{Training and testing with source statistics}
\label{sec:source_retraining}
Changing only inference statistics creates a mismatch between the inputs seen during training and testing. Training again with source statistics removes that mismatch while still allowing unlabelled target training data in UDA. The pooled changes relative to the benchmark are then approximately zero on UCIHAR, $-3.3$ on HHAR, $-1.5$ on WISDM and $-6.6$ on FD (Table~\ref{tab:source_retraining}). The remaining loss on HHAR passes Holm correction at $p<0.05$; the other retraining differences do not. Consistent training and inference reduce the gap, but do not guarantee recovery.

\subsection{Random offsets during training}
\label{sec:augmentation_results}
Offset augmentation adds a random constant to each training window's channel, making it possible for the model to learn from signals with different means. The source-only comparison (Table~\ref{tab:source_augmentation}) shows gains of 6.5 and 7.9 points on HHAR and WISDM over standardisation using test statistics, both passing the paired Holm-adjusted tests at $p<0.05$. UCIHAR and FD have lower mean scores with intervals that include zero. Combined gain and offset augmentation can perform differently, as the appendix records.

For DANN, the same training protocol using source statistics with offset augmentation gives scores within 1.8 points of the benchmark on UCIHAR and HHAR, and 6.9 points higher on WISDM. On FD it gives a score 18.7 points lower (Table~\ref{tab:dann_augmentation}). The WISDM and FD differences pass Holm correction at $p<0.05$. Amplitude may carry class information for bearing faults; the experiment does not test that explanation directly. The result limits the use of offset augmentation as a general substitute for target standardisation.
\begin{table}[t]
    \centering
    \caption{DANN trained with source statistics
    and offset augmentation compared with DANN trained
    and evaluated under the benchmark protocol.
    Differences are reported with 95\% confidence
    intervals over domain pairs. Double asterisks
    denote $p<0.05$ after Holm's correction within
    the dataset's comparisons.}
    \label{tab:dann_augmentation}
    \small
    \begin{tabular}{lccc}
        \toprule
        Dataset & Benchmark & Source + shift
        & Difference [95\% CI] \\
        \midrule
        UCIHAR & 88.8 & 87.2
        & $-1.6$ [$-5.8,2.6$] \\

        HHAR & 74.2 & 76.0
        & $+1.8$ [$-1.5,5.2$] \\

        WISDM & 55.4 & 62.3
        & $+6.9$ [$2.2,11.6$]$^{**}$ \\

        FD & 88.8 & 70.1
        & $-18.7$ [$-30.8,-6.7$]$^{**}$ \\
        \bottomrule
    \end{tabular}
\end{table}

\subsection{Per-window standardisation}
\label{sec:window_standardisation}
Per-window standardisation uses only the current input and needs no previous target samples. It raises the source-only score on UCIHAR and HHAR relative to source statistics but lowers it on WISDM, FD and Sleep-EDF (Table~\ref{tab:window_standardisation}). Removing the mean alone gives different results from removing both the mean and scale.

\subsection{Limited and single-class recordings}
\label{sec:limited_calibration}
The amount and composition of the recording also matter. In the limited-statistics experiment, 64 target windows give 83.6 macro-F1 on UCIHAR, whereas using statistics from a single class gives 49.2 (Table~\ref{tab:limited_calibration}). This is consistent with Equation~\ref{eq:class_mixture}: the estimated mean and standard deviation depend on class proportions. A recording can be long enough to estimate the mean of one activity accurately and still be unsuitable for standardising other activities.

\section{Test-time adaptation on class-sorted and shuffled streams}
\label{sec:tta}
\subsection{Effect of sample order}
\label{sec:stream_order_results}
When no calibration recording is available, an online method can estimate statistics from incoming windows. A short sequence of sensor data may contain only one activity or operating condition. Shuffled test windows, by comparison, usually contain more varied classes. This difference changes what batch statistics represent.

Input standardisation operates on the sensor measurements before they enter the model. Batch normalisation (BN) operates on activations inside the network. Test-time BN replaces stored activation statistics with statistics from the current batch; TENT also adjusts BN affine parameters to minimise prediction entropy \citep{nado2020prediction,wang2021tent}. Both methods therefore depend on which windows appear together. The sensor inputs themselves continue to use source statistics in this comparison.

\begin{figure}[t]
        \centering
        \includegraphics[width=\linewidth]
        {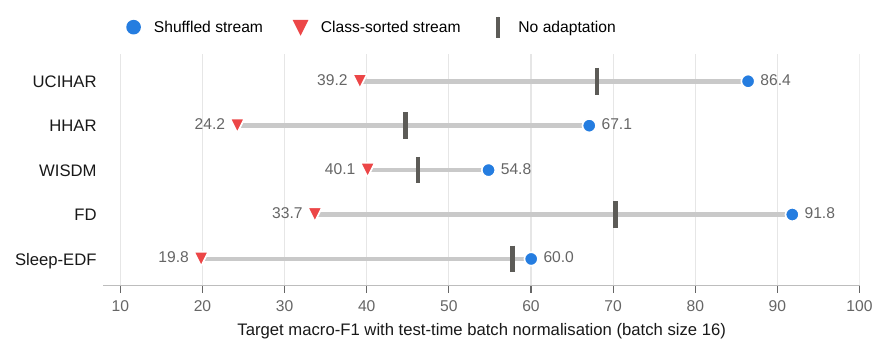}
        \caption{Test-time batch normalisation on shuffled and class-sorted streams of the same target test windows, using source input statistics, 10 pairs, five seeds and batch size 16. Vertical grey marks denote no adaptation. TENT gives similar scores, within 0.7 points of BN in the rounded results (Table~\ref{tab:stream_order_results}). Class-sorted streams are synthetic stress tests.}
    \label{fig:stream_order}
    \end{figure}

Figure~\ref{fig:stream_order} shows test-time BN on the same target test windows under shuffled and class-sorted orders. TENT gives similar scores (Table~\ref{tab:stream_order_results}). All input preprocessing uses source statistics. With batch size 16, BN achieves 91.8 macro-F1 on shuffled FD windows, but 33.7 on class-sorted windows. On Sleep-EDF it changes from 60.0 to 19.8. Both BN and TENT score below the no adaptation on all five class-sorted datasets (Table~\ref{tab:stream_order_results}). The Dirichlet-based intermediate condition also produces lower scores on FD and Sleep-EDF (Table~\ref{tab:dirichlet_results}). The experiment shows sensitivity to class composition; it does not estimate performance on an actual chronological recording.

\subsection{Comparison with published methods}
\label{sec:published_tta_results}
\begin{figure}[t]
        \centering
        \includegraphics[width=\linewidth]
        {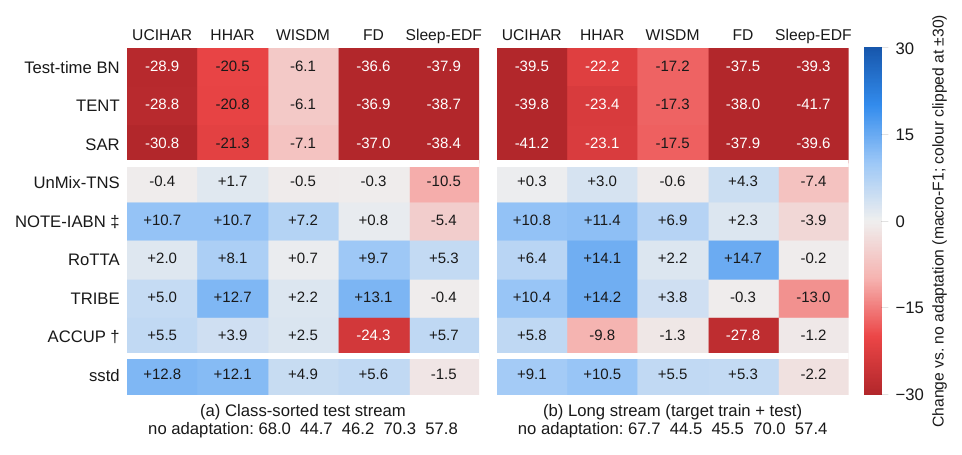}
        \caption{Change in macro-F1 relative to no adaptation (baseline scores below each panel). (a) Class-sorted target test streams. (b) Longer class-sorted streams containing target training and test windows; only test windows contribute to the score. Each comparison uses 10 pairs, five seeds and batch size 16. Positive values indicate higher scores than no adaptation. $\dagger$ ACCUP is an independent reimplementation; $\ddagger$ NOTE-IABN uses a separately trained source model, so its difference includes the source architecture and training change. Values are means of per-pair differences; colour is clipped at $\pm30$ points, but cell labels retain the actual values. The final row, \texttt{sstd}, denotes running standardisation.}
    \label{fig:stream_methods}
    \end{figure}

The next comparison evaluates methods that address changing or correlated test distributions. In the class-sorted short-stream experiment, NOTE trained with instance-aware batch normalisation (IABN) has the highest mean among published methods on UCIHAR and WISDM, TRIBE on HHAR and FD, and the ACCUP reimplementation on Sleep-EDF. The test-time-only IABN replacement is a separate diagnostic, not the published NOTE training setting. Table~\ref{tab:published_tta} gives absolute scores; Figure~\ref{fig:stream_methods} reports changes relative to no adaptation.

\subsection{Running input standardisation}
\label{sec:running_standardisation}
Running standardisation (\texttt{sstd}) estimates channel-wise gain $g_n$ and offset $d_n$ from the observed target stream in units obtained using source statistics. The estimates follow Equation~\ref{eq:class_balanced_gain}, using the source class mixture rather than predicted class proportions: $\bar{m}_n$ and $V_n$ are the source mixture mean and variance, and $M_n$ and $W_n$ are the observed target mean and variance, computed up to the end of the current batch. Variances are bounded below by $10^{-8}$ before division. Early estimates may be unreliable because few windows have arrived, so the correction starts near the identity transformation (gain one, offset zero) and gradually gives more weight to the target estimate:
\begin{equation}
    w_n = \frac{n}{n+N_0},
    \qquad N_0=32,
    \label{eq:running_weight}
\end{equation}
\begin{equation}
    \widetilde{g}_n =
    w_n g_n + (1-w_n),
    \qquad
    \widetilde{d}_n = w_n d_n.
    \label{eq:running_correction}
\end{equation}
\begin{equation}
    z_{\mathrm{corr}} =
    \frac{z-\widetilde{d}_n}
         {\widetilde{g}_n}.
    \label{eq:running_input}
\end{equation}
Here $n$ counts windows through the end of the current batch, and $N_0=32$ controls how quickly the correction is introduced. Model parameters remain unchanged. Under class-sorted short streams, running standardisation gives 80.8, 56.8, 51.1, 75.8 and 56.3 macro-F1 on UCIHAR, HHAR, WISDM, FD and Sleep-EDF. It has the highest mean on UCIHAR in this condition, but no comparison against the highest-scoring published method passes Holm correction in its favour. On shuffled HHAR, it scores 5.2 points below TENT (adjusted $p=0.0098$). On class-sorted Sleep-EDF at batch 16, it scores below ACCUP (adjusted $p=0.049$).

\subsection{Stream length and source training}
\label{sec:stream_length}
Adding target training windows to the stream changes the sequence of adaptation updates. Evaluation still counts only the test windows. On FD, RoTTA changes from 79.9 in the short class-sorted stream to 84.7 in the long stream, whereas TRIBE changes from 83.4 to 69.7. On Sleep-EDF, TRIBE changes from 57.3 to 44.4 (Table~\ref{tab:long_stream}). No one method ranks highest in all conditions.

Offset augmentation during source training also changes the no-adaptation baseline. On the offset-trained Sleep-EDF model, RoTTA and ACCUP score 62.4 and 63.3 versus 56.6 without adaptation; BN and TENT score 19.0 and 18.1. Running standardisation adds little to the offset-trained model in the evaluated class-sorted conditions. These comparisons separate the benefit of stronger source training from the benefit of test-time updates.

\subsection{ACCUP reimplementation}
\label{sec:accup_results}
ACCUP is a time series TTA method using contrastive clustering and prototype-based prediction \citep{gong2025accup}. The experiments here use an independent reimplementation; they are not a claim about the exact behaviour of the authors' implementation. With source statistics, it raises mean scores on UCIHAR, HHAR and WISDM in shuffled short streams. On FD the mean changes relative to no adaptation are $-11.6$ points when shuffled, $-24.3$ when class-sorted and $-27.8$ in the longer class-sorted stream. Each FD comparison passes Holm correction at $p<0.05$ (Table~\ref{tab:accup_results}).

A small check under shuffled ordering and standardisation using test statistics gives a UCIHAR gain of 4.3 points over five pairs with one seed, close to the published 4.0-point gain. On three FD pairs with one seed, the gain changes from $+3.8$ points with test statistics to $-4.3$ points with source statistics. These checks suggest sensitivity of this reimplementation to preprocessing but are not full reproduction experiments. They do not establish which preprocessing produced ACCUP's published results. Appendix~\ref{app:accup_implementation} records implementation choices.

\subsection{Negative result: class-balanced correction}
\label{sec:class_balanced}
One explanation for unreliable stream statistics is the changing class mixture. A class-conditioned correction estimates the source mean and variance for the predicted class proportions, instead of treating the source mixture as fixed. Appendix~\ref{app:class_balanced} gives its derivation. In the initial three-seed comparison, the prediction-based variant adds 3.4 points over running standardisation on HHAR ($p<0.05$, Holm-adjusted), but is level or worse on the other four datasets. Even providing the true labels produces only 1--2 points of additional mean gain on four datasets and about 9 on HHAR (Table~\ref{tab:class_balanced_additional}).

\section{Related work}
\label{sec:related_work}
\paragraph{Evaluation of adaptation.} AdaTime and UDA-4-TSC provide common time series evaluation frameworks \citep{ragab2023adatime,ismailfawaz2025benchmark}. Prior evaluation studies examine unsupervised model selection and the use of target labels \citep{musgrave2021reality,ericsson2023better,lalou2025skada}; broader studies discuss how test information can affect evaluation \citep{kapoor2023leakage}. The present work separates unlabelled test information used by input preprocessing from information used to select model parameters.

\paragraph{Normalisation under distribution shift.} Prediction-time BN can reduce covariate shift \citep{nado2020prediction}. TaskNorm studies transductive and non-transductive batch normalisation in few-shot learning \citep{bronskill2020tasknorm}. Reversible instance normalisation (RevIN) uses per-input statistics for time series forecasting \citep{kim2022revin}, while Euclidean alignment reduces between-subject differences in electroencephalography \citep{he2020alignment}. These studies provide precedents for the role of normalisation and information access. This study quantifies the effect of per-file input standardisation in the released time series adaptation implementations.

\paragraph{Continual adaptation.} TENT minimises prediction entropy \citep{wang2021tent}; NOTE, RoTTA, SAR, TRIBE and UnMix-TNS address changing distributions, unreliable predictions or class-correlated batches \citep{gong2022note,yuan2023rotta,niu2023sar,su2024tribe,tomar2024unmix}. ACCUP studies time series TTA \citep{gong2025accup}. Evaluation work on TTA considers model selection, source-model quality and long streams \citep{zhao2023pitfalls,press2023rdumb}. The experiments here vary input standardisation and sample ordering together, retaining an input-only correction as a reference.

\section{Discussion and limitations}
\label{sec:discussion}
\subsection{What the benchmark scores measure}
\label{sec:interpretation}
Comparing adaptation methods under common target standardisation is valid for a declared transductive protocol. However, the resulting improvement over a source-only model using test statistics measures the benefit after the preprocessing step. It does not measure the entire benefit over a fixed-source predictor. A model can be source-only in parameter training while still using target-dependent preprocessing at inference. The distinction matters when reporting results intended to represent deployment.

\subsection{Recommendations for evaluation}
\label{sec:recommendations}
Five reporting practices follow from the measured comparisons.
\begin{enumerate}
\item Report no adaptation with source training statistics, alongside a baseline using any target-dependent preprocessing.
\item State which samples determine the preprocessing statistics at training and inference, including transformations already applied to distributed data.
\item Report prior calibration separately from full-test-set access, specifying the size and composition of the calibration recording.
\item Evaluate TTA under shuffled and correlated sample orders, different batch sizes and stream lengths. Use actual chronological recordings when estimating a particular deployment's performance.
\item Distinguish transductive, calibrated and online prediction tracks rather than treating them as interchangeable. Existing benchmark comparisons can be retained under their declared information assumptions.
\end{enumerate}

\subsection{Limitations}
\label{sec:limitations}
\paragraph{Coverage and statistical dependence.} The datasets represent wearable motion, one bearing fault task and one sleep staging task. The 30-pair evaluation (12 for FD) covers four datasets; source-free experiments use five pairs per dataset. Different transfer pairs may share subjects, so the paired tests and intervals do not establish independent population-level effects. The effect of signal amplitude on FD remains untested.

\paragraph{Data preparation and deployment.} Two WISDM subject files are not reproduced exactly by the reconstruction check. Calibration uses existing target training splits, not prospectively collected recordings. The class-sorted and Dirichlet-based streams control class composition but do not reproduce sensor drift, natural activity transitions or chronological operating changes.

\paragraph{Implementation and tuning.} Several TTA methods are ports of image implementations; ACCUP is independently reimplemented and checked only on small samples. Default hyperparameters and a nine-setting grid for two UDA methods do not establish the best achievable score for each protocol. A broader search or different implementation may change the measured differences.

\paragraph{Audit scope.} Repository history identifies the inspected loader behaviour in the versions examined. It does not establish which versions produced previously published results or which preprocessing is used in uninspected codebases.

\section{Conclusion}
\label{sec:conclusion}
The released AdaTime loader uses complete test statistics, providing a form of input adaptation even when a classifier is trained only on source data. Across four datasets, this changes source-only macro-F1 by 4.8--15.0 points; removing those statistics from four benchmark-trained adaptation methods reduces pooled scores by 6.1--14.8 points. Separate target calibration produces close mean scores in the tested conditions. Source-statistics training and offset augmentation reduce the gap on activity recognition, but do not recover the benchmark scores on FD. Online comparisons also show that test-time adaptation performance depends on the order of incoming samples, stream length and source training procedure. Reporting input preprocessing and model adaptation separately makes clear what target information a benchmark score requires.

\section*{Use of AI tools}
AI tools assisted with experiment and analysis code, dataset reconstruction, adaptation method implementations, statistical analysis, figure preparation and reference checks. ChatGPT (OpenAI) assisted with manuscript drafting and language editing. The author takes responsibility for the content of this manuscript.

\FloatBarrier
\bibliographystyle{plainnat}
\bibliography{main}

\clearpage
\appendix

\FloatBarrier
\section{Dataset and preprocessing details}
\label{app:datasets}

\subsection{Dataset provenance}
\label{app:dataset_provenance}

Table~\ref{tab:dataset_provenance} lists the domains, input dimensions and data sources. UCIHAR, FD and Sleep-EDF use the AdaTime files \citep{ragab2023adatime}; HHAR, WISDM and the cross-device setting use reconstructed recordings.

\begin{table}[htbp]
    \centering
    \caption{Dataset provenance and input dimensions.
    The input shape denotes the number of channels
    and time steps per window.}
    \label{tab:dataset_provenance}
    \small
    \begin{tabular}{llcl}
        \toprule
        Dataset & Domains & Input shape & Data source \\
        \midrule
        UCIHAR & 30 subjects
        & $9 \times 128$ & AdaTime files \\

        HHAR & 9 subjects
        & $3 \times 128$ & Reconstructed recordings \\

        WISDM & 19 subjects
        & $3 \times 128$ & Reconstructed recordings \\

        FD & 4 conditions
        & $1 \times 5120$ & AdaTime files \\

        Sleep-EDF & Subjects
        & $1 \times 3000$ & AdaTime files \\

        HHAR-device & 4 phone models
        & $3 \times 128$ & Reconstructed recordings \\
        \bottomrule
    \end{tabular}
\end{table}

\paragraph{UCIHAR.}
UCIHAR contains accelerometer and gyroscope measurements
from 30 participants performing six activities
\citep{anguita2013ucihar}. Each input window contains
nine channels and 128 time steps. Subjects define
the source and target domains.

\paragraph{HHAR.}
HHAR contains activity recordings collected using
different mobile devices \citep{stisen2015hhar}.
The cross-subject setting uses the nine subjects
recorded with the \texttt{samsungold} phone category.
The input consists of three sensor channels and
128 time steps.

\paragraph{WISDM.}
WISDM contains accelerometer measurements collected
during six activities \citep{kwapisz2011wisdm}.
The experiments retain 19 subjects. The remaining
17 subjects lack one or more activity classes in
their test splits.

\paragraph{Bearing fault diagnosis.}
The FD dataset contains measurements from the
Paderborn bearing benchmark
\citep{lessmeier2016bearing}.
Four operating conditions define the domains.
Each input consists of one channel and 5120
time steps, with three classification categories.

\paragraph{Sleep-EDF.}
Sleep-EDF contains electroencephalogram recordings
used for sleep stage classification
\citep{kemp2000sleep,goldberger2000physionet}.
The experiments use the Fpz-Cz channel, with
3000 time steps per window and five sleep stage
categories. Individual subjects define the domains.

\paragraph{HHAR cross-device setting.}
The additional device setting contains recordings
from the same nine subjects using four phone models.
The recordings are resampled to 50 Hz without
subject-level standardisation. Phone models rather
than subjects define the domains.

\subsection{Original source-to-target domain pairs}
\label{app:original_pairs}

Table~\ref{tab:original_pairs} lists the ordered
domain pairs used in the original AdaTime evaluation.
The first index identifies the source domain and
the second identifies the target domain. Domain
indices follow the distributed dataset identifiers.

\begin{table}[htbp]
    \centering
    \caption{Original source-to-target domain pairs.
    The cross-device setting is constructed separately
    and includes all 12 ordered pairs of four devices.}
    \label{tab:original_pairs}
    \small
    \begin{tabular}{lp{0.72\linewidth}}
        \toprule
        Dataset & Ordered pairs $(s,t)$ \\
        \midrule

        UCIHAR &
        $(2,11)$, $(6,23)$, $(7,13)$, $(9,18)$,
        $(12,16)$, $(18,27)$, $(20,5)$, $(24,8)$,
        $(28,27)$, $(30,20)$ \\

        HHAR &
        $(0,6)$, $(1,6)$, $(2,7)$, $(3,8)$,
        $(4,5)$, $(5,0)$, $(6,1)$, $(7,4)$,
        $(8,3)$, $(0,2)$ \\

        WISDM &
        $(7,18)$, $(20,30)$, $(35,31)$, $(17,23)$,
        $(6,19)$, $(2,11)$, $(33,12)$, $(5,26)$,
        $(28,4)$, $(23,32)$ \\

        FD &
        $(0,1)$, $(0,3)$, $(1,0)$, $(1,2)$,
        $(1,3)$, $(2,1)$, $(2,3)$, $(3,0)$,
        $(3,1)$, $(3,2)$ \\

        Sleep-EDF &
        $(0,11)$, $(7,18)$, $(9,14)$, $(12,5)$,
        $(16,1)$, $(3,19)$, $(18,12)$, $(13,17)$,
        $(5,15)$, $(6,2)$ \\

        \bottomrule
    \end{tabular}
\end{table}

\subsection{Additional domain pairs}
\label{app:expanded_pairs}

The 30-pair evaluation (12 for FD) retains all original domain
pairs. The remaining ordered pairs are randomly
permuted using the NumPy random number generator
initialised with seed 2027. Additional pairs are
selected from this permutation until the required
pair count is reached.

UCIHAR, HHAR and WISDM each contain 30 evaluated
pairs. FD contains all 12 ordered combinations
of its four operating conditions.

\subsection{Reconstruction of HHAR and WISDM}
\label{app:reconstruction}

The distributed HHAR and WISDM files already contain subject-standardised measurements. To recover the original signal offsets and scales, both datasets were rebuilt without that transformation. Reapplying it to the reconstructed measurements and comparing them with the distributed files gives the checks in Table~\ref{tab:reconstruction_checks}.

\begin{table}[htbp]
    \centering
    \caption{Agreement between reconstructed datasets
    after subject-level standardisation and the
    files distributed with AdaTime.}
    \label{tab:reconstruction_checks}
    \small
    \begin{tabular}{lcl}
        \toprule
        Dataset & Subjects reproduced & Agreement \\
        \midrule
        HHAR & 9/9
        & Maximum absolute difference $3\times10^{-7}$ \\

        WISDM & 17/19
        & Exact agreement for the matched subjects \\
        \bottomrule
    \end{tabular}
\end{table}

The reconstructed recordings are retained in
their original units for the comparisons between
source and target standardisation.

\FloatBarrier
\section{Implementation details}
\label{app:implementation}

\subsection{Training configurations}

The primary experiments use the one-dimensional CNN
provided by AdaTime. The method-specific learning
rates and adaptation loss weights follow the
configurations in the corresponding repositories.

Table~\ref{tab:training_config} reports the common
training settings.

\begin{table}[htbp]
    \centering
    \caption{Common training settings for the primary
    CNN experiments. Learning rates depend on the
    adaptation method.}
    \label{tab:training_config}
    \small
    \begin{tabular}{lccc}
        \toprule
        Dataset & Epochs & Batch size & Weight decay \\
        \midrule
        UCIHAR    & 40 & 32  & $10^{-4}$ \\
        HHAR      & 40 & 32  & $10^{-4}$ \\
        WISDM     & 40 & 32  & $10^{-4}$ \\
        FD        & 40 & 32  & $10^{-4}$ \\
        Sleep-EDF & 40 & 128 & $10^{-4}$ \\
        \bottomrule
    \end{tabular}
\end{table}

The initial experiments use three seeds.
The 30-pair evaluation (12 for FD) and the main
test-time adaptation comparisons use five
seeds, numbered 0 through 4.

The backbone experiments evaluate ResNet18 and
temporal convolutional network backbones.
The NOTE-IABN configuration uses a CNN
trained with instance-aware batch
normalisation layers.

\subsection{Experimental coverage}

The experiment families differ in their numbers of
domain pairs, seeds and evaluated methods.
Table~\ref{tab:experimental_coverage} records
these differences.

\begin{table}[htbp]
    \centering
    \caption{Coverage of the experiment families.
    The pair count applies per evaluated dataset.}
    \label{tab:experimental_coverage}
    \small
    \begin{tabular}{p{0.47\linewidth}cc}
        \toprule
        Experiment & Pairs & Seeds \\
        \midrule
        Original source-only comparison
        & 10 & 5 \\

        Initial UDA experiments
        & 10 & 3--5 \\

        Source-free adaptation
        & 5 & 3 \\

        Architecture comparison
        & 10 & 3 \\

        Hyperparameter re-tuning
        & 10 & 3 \\

        Window-level standardisation
        & 10 & 3 \\

        Class-balanced correction
        & 10 & 3 \\

        30-pair evaluation (12 for FD)
        & 12--30 & 5 \\

        Published test-time adaptation methods
        & 10 & 5 \\

        HHAR cross-device evaluation
        & 12 & 3 \\
        \bottomrule
    \end{tabular}
\end{table}

Scores from different experiments should not be combined as though they use identical models, seeds or domain pairs.

\subsection{Training-time augmentation}

The augmentation procedure applies an independently
sampled gain and offset to each channel of an input
window, as defined in Equation~\ref{eq:augmentation}.
Table~\ref{tab:augmentation} specifies the evaluated parameter ranges.

The gain and offset remain constant across the
time steps within a channel. The transformation
is applied in units obtained using source statistics during
training. Augmented models are evaluated without
augmentation at inference.

\begin{table}[t]
    \centering
    \caption{Scale and offset augmentation settings.
    The same transformation is applied across the
    time steps of a given channel within a window.}
    \label{tab:augmentation}
    \small
    \begin{tabular}{lcc}
        \toprule
        Setting & $S_{\mathrm{gain}}$
                & $S_{\mathrm{shift}}$ \\
        \midrule
        None       & 1    & 0    \\
        L1         & 1.25 & 0.25 \\
        L2         & 1.5  & 0.5  \\
        L3         & 2    & 1    \\
        L4         & 3    & 2    \\
        Scale only & 2    & 0    \\
        Shift only & 1    & 1    \\
        \bottomrule
    \end{tabular}
\end{table}

\subsection{Implementation of test-time adaptation methods}
\label{app:tta_implementations}

UnMix-TNS, RoTTA, NOTE, SAR and TRIBE are adapted
from their released implementations. ACCUP is
independently reimplemented from its published
description.

The adaptation of image-based implementations
to time series requires changes to the axes
over which statistics are computed and to the
input augmentation operations. Statistics are
computed over the time dimension. For RoTTA
and TRIBE, strong augmentation uses per-channel
gain sampled from $\mathcal{N}(1,0.1^2)$ and
additive noise sampled from
$\mathcal{N}(0,0.1^2)$ in standardised units.

\paragraph{UnMix-TNS.}
The number of mixture components is set to 16
\citep{tomar2024unmix}.

\paragraph{RoTTA.}
The robust batch normalisation coefficient is
0.05. The memory capacity and update interval
are both 64. Model updates use Adam with a
learning rate of $10^{-3}$ and teacher
momentum of 0.001 \citep{yuan2023rotta}.

\paragraph{NOTE.}
The instance-aware batch normalisation parameter
is set to 4. The prediction-balanced reservoir
has a capacity of 64. Model updates use Adam
with a learning rate of $10^{-4}$ and batch
normalisation momentum of 0.01
\citep{gong2022note}.

Two configurations are evaluated. NOTE-IABN
uses a source model trained with instance-aware
batch normalisation. The diagnostic configuration
replaces conventional batch normalisation layers
only at inference.

\paragraph{SAR.}
All batch normalisation layers are included
in adaptation. This differs from the original
implementation, which excludes selected
layers in the final network block. Updates
are skipped when no reliable sample is
available \citep{niu2023sar}.

\paragraph{TRIBE.}
The balanced normalisation parameters are
$\eta=0.01$ and $\gamma=0$.
The tri-network configuration uses
$H_0=0.05$ and $\lambda=0.5$.
Model updates use Adam with a learning
rate of $10^{-3}$. Updates are skipped
when no confident sample is available
\citep{su2024tribe}.

\subsection{ACCUP reimplementation}
\label{app:accup_implementation}

The ACCUP reimplementation follows the
contrastive clustering and prototype-based
prediction procedure described by
\citet{gong2025accup}.

Table~\ref{tab:accup_hyperparameters} reports
the dataset-specific settings.

\begin{table}[htbp]
    \centering
    \caption{Hyperparameters used in the ACCUP
    reimplementation. HHAR and WISDM use the
    UCIHAR configuration.}
    \label{tab:accup_hyperparameters}
    \small
    \begin{tabular}{lrrrr}
        \toprule
        Dataset & $K$ & $\eta$ & $\tau$ & Learning rate \\
        \midrule
        UCIHAR    & 10  & 20 & 0.7 & $3\times10^{-4}$ \\
        HHAR      & 10  & 20 & 0.7 & $3\times10^{-4}$ \\
        WISDM     & 10  & 20 & 0.7 & $3\times10^{-4}$ \\
        FD        & 100 & 1  & 0.6 & $3\times10^{-4}$ \\
        Sleep-EDF & 50  & 50 & 0.3 & $10^{-5}$ \\
        \bottomrule
    \end{tabular}
\end{table}

The implementation uses Adam, keeps the
classifier parameters fixed and places batch
normalisation layers in evaluation mode.

Magnitude warping uses a cubic spline through
four knots sampled from $\mathcal{N}(1,0.2^2)$.
The prototype support set is initialised using
the classifier weights. Prediction selection
uses entropy to choose between the ensemble
prediction and the prototype prediction.

The contrastive denominator contains negative
examples according to Equation~5 of the
published ACCUP formulation. Anchors without
negative examples are excluded from the
contrastive update.

With a batch size of one, this implementation
therefore performs prototype-based prediction
without a contrastive parameter update.

\subsection{Class-balanced input correction}
\label{app:class_balanced}

For one channel, let $p_{ik}$ be the predicted probability that window $i$ belongs to class $k$. Let $m_k$ be the mean and $q_k$ the mean squared value of the source channel within class $k$. The source mean and variance for the observed target class mixture are
\begin{equation}
    \bar{m}_n =
    \frac{1}{n}
    \sum_{i=1}^{n}
    \sum_{k=1}^{K}
    p_{ik}m_k,
    \label{eq:class_balanced_mean}
\end{equation}
\begin{equation}
    V_n =
    \frac{1}{n}
    \sum_{i=1}^{n}
    \sum_{k=1}^{K}
    p_{ik}q_k
    -
    \bar{m}_n^2.
    \label{eq:class_balanced_variance}
\end{equation}
Let $M_n$ and $W_n$ be the observed target mean and variance after $n$ windows, respectively.

Assuming a change in gain and offset, the estimated
gain and offset are

\begin{equation}
    g_n = \sqrt{\frac{W_n}{V_n}},
    \qquad
    d_n = M_n-g_n\bar{m}_n.
    \label{eq:class_balanced_gain}
\end{equation}

The corrected input is

\begin{equation}
    z_{\mathrm{corr}} =
    \frac{z-d_n}{g_n}.
    \label{eq:class_balanced_input}
\end{equation}

The prediction-based variants estimate class composition from model predictions. The sequential variant (\texttt{cbstd}) feeds predictions back into the next correction; the decoupled variant (\texttt{cbstd\_dec}) uses predictions from the \texttt{sstd} correction instead. The oracle variant uses true target labels. All three apply the shrinkage in Equation~\ref{eq:running_correction}; means and variances are estimated using observations through the current batch, and variances are bounded below by $10^{-8}$.

The oracle uses Level 4 information and supplies true target class proportions to this correction.

\FloatBarrier
\section{Additional domain adaptation results}
\label{app:uda_results}

\subsection{Source-only augmentation results}

Table~\ref{tab:all_augmentation} reports the
augmentation comparisons on the original domain
pair sets. These experiments precede the 30-pair evaluation (12 for FD) reported in the main manuscript.

\begin{table}[htbp]
    \centering
    \caption{Source-only macro-F1 across augmentation
    settings on the original 10 domain pairs.
    Results use five seeds. All augmented classifiers
    use source statistics at inference.
    The Test column uses test statistics
    without model adaptation.}
    \label{tab:all_augmentation}
    \scriptsize
    \setlength{\tabcolsep}{3pt}
    \begin{tabular}{lrrrrrrrr}
        \toprule
        Dataset & Source & Test & L1 & L2
        & L3 & L4 & Scale & Shift \\
        \midrule
        UCIHAR
        & 68.0 & 84.4 & 84.0 & 87.6
        & 89.1 & 81.1 & 85.9 & 87.0 \\

        HHAR
        & 44.7 & 63.6 & 57.3 & 66.5
        & 67.1 & 66.1 & 53.1 & 67.2 \\

        WISDM
        & 46.2 & 52.9 & 51.7 & 50.7
        & 52.4 & 43.3 & 42.0 & 56.5 \\

        FD
        & 70.3 & 78.6 & 70.5 & 73.3
        & 69.0 & 69.7 & 69.7 & 74.3 \\

        Sleep-EDF
        & 57.8 & 57.0 & 58.1 & 57.3
        & 55.2 & 51.4 & 57.5 & 56.9 \\
        \bottomrule
    \end{tabular}
\end{table}

The highest-scoring augmentation setting differs by dataset. Selecting it from these target scores would require target labels; the table is a sensitivity comparison, not a selection rule.

The results from the 30-pair evaluation (12 for FD) in
Section~\ref{sec:augmentation_results}
provide the primary estimates for the
offset augmentation comparison.

\subsection{Benchmark performance across UDA methods}

Table~\ref{tab:all_uda_benchmark} reports the
benchmark scores of the 12 evaluated unsupervised
domain adaptation methods on the original
domain pair sets.

\begin{table}[htbp]
    \centering
    \caption{Mean macro-F1 under per-file standardisation
    during training and inference. Results use the
    original AdaTime domain pair sets.}
    \label{tab:all_uda_benchmark}
    \small
    \begin{tabular}{lrrrrr}
        \toprule
        Method & UCIHAR & HHAR & WISDM & FD & Sleep-EDF \\
        \midrule
        DANN       & 88.3 & 77.6 & 57.3 & 91.6 & 60.1 \\
        Deep CORAL & 88.0 & 71.6 & 54.6 & 88.8 & 60.7 \\
        CoDATS     & 89.0 & 74.7 & 58.1 & 88.4 & 57.7 \\
        CoTMix     & 90.3 & 84.2 & 59.3 & 78.0 & 57.6 \\
        MMDA       & 88.6 & 77.7 & 53.2 & 89.6 & 63.2 \\
        DDC        & 85.5 & 66.4 & 55.5 & 88.8 & 60.1 \\
        HoMM       & 90.6 & 74.0 & 57.0 & 89.7 & 59.5 \\
        DSAN       & 90.9 & 79.6 & 60.3 & 89.7 & 59.0 \\
        AdvSKM     & 86.2 & 62.8 & 54.0 & 88.3 & 60.4 \\
        DIRT-T     & 91.2 & 79.5 & 61.2 & 90.9 & 55.0 \\
        CDAN       & 89.2 & 77.9 & 49.6 & 91.3 & 60.1 \\
        SASA       & 86.3 & 74.2 & 50.8 & 87.7 & 55.2 \\
        \bottomrule
    \end{tabular}
\end{table}

\subsection{Deployment change across UDA methods}

Table~\ref{tab:all_uda_deployment} reports the change
in performance when source statistics replace
target test statistics at inference. The trained
model parameters remain unchanged.

\begin{table}[htbp]
    \centering
    \caption{Change in macro-F1 when benchmark-trained
    models use source statistics at inference.
    Negative values indicate a reduction relative to
    the benchmark protocol.}
    \label{tab:all_uda_deployment}
    \small
    \begin{tabular}{lrrrrr}
        \toprule
        Method & UCIHAR & HHAR & WISDM & FD & Sleep-EDF \\
        \midrule
        DANN       & -8.1  & -15.4 & -11.5 & -18.3 & +0.4 \\
        Deep CORAL & -14.2 & -18.0 & -7.1  & -15.8 & +0.2 \\
        CoDATS     & -11.6 & -17.2 & -10.6 & -10.0 & +1.0 \\
        CoTMix     & -12.7 & -5.0  & -11.3 & -11.7 & +0.7 \\
        MMDA       & -9.8  & -20.4 & -11.8 & -7.7  & +0.8 \\
        DDC        & -17.4 & -18.0 & -8.0  & -14.9 & +0.5 \\
        HoMM       & -10.9 & -18.1 & -8.4  & -17.4 & +0.5 \\
        DSAN       & -5.3  & -10.5 & -13.4 & -16.8 & -0.3 \\
        AdvSKM     & -15.8 & -16.2 & -6.9  & -16.4 & +0.5 \\
        DIRT-T     & -2.2  & -5.7  & -6.9  & -3.9  & +2.0 \\
        CDAN       & -8.5  & -16.5 & -4.4  & -16.5 & +0.3 \\
        SASA       & -13.3 & -18.0 & -6.5  & -10.3 & +0.6 \\
        \midrule
        Pooled     & -10.8 & -14.9 & -8.9  & -13.3 & +0.6 \\
        \bottomrule
    \end{tabular}
\end{table}

The decrease in mean performance extends across
all 12 methods on UCIHAR, HHAR, WISDM and FD.
Sleep-EDF exhibits a different pattern, with
small changes relative to the benchmark protocol.

\subsection{Training with source statistics}

Table~\ref{tab:all_uda_retraining} reports the change
relative to benchmark performance when both training
and inference use source statistics.

\begin{table}[htbp]
    \centering
    \caption{Change in macro-F1 after training and
    evaluating each method with fixed source
    statistics, relative to its benchmark score.}
    \label{tab:all_uda_retraining}
    \small
    \begin{tabular}{lrrrrr}
        \toprule
        Method & UCIHAR & HHAR & WISDM & FD & Sleep-EDF \\
        \midrule
        DANN       & +0.4 & -2.6 & -3.0 & -8.7  & +0.2 \\
        Deep CORAL & -0.4 & -4.1 & -3.9 & -9.6  & -0.2 \\
        CoDATS     & -2.9 & -3.9 & -4.7 & -9.5  & +0.5 \\
        CoTMix     & -2.7 & -6.4 & -0.9 & -4.1  & +0.5 \\
        MMDA       & +0.7 & -5.1 & +2.2 & -7.0  & +0.1 \\
        DDC        & -5.1 & -5.8 & -5.2 & -9.0  & +0.2 \\
        HoMM       &  0.0 & -4.0 & -1.2 & -9.7  & -0.1 \\
        DSAN       & +2.2 & -2.8 & +0.3 & -8.4  & -0.6 \\
        AdvSKM     & -2.4 & -5.2 & -0.1 & -9.1  & +0.3 \\
        DIRT-T     & +1.6 & -0.9 & -2.3 & +0.9  & +1.3 \\
        CDAN       & +0.4 & -4.0 & +4.2 & -7.1  &  0.0 \\
        SASA       & -0.8 & -2.1 & -1.5 & -10.6 & +0.6 \\
        \midrule
        Pooled     & -0.7 & -3.9 & -1.4 & -7.7  & +0.2 \\
        \bottomrule
    \end{tabular}
\end{table}

Retraining reduces the pooled deployment loss
on all four datasets exhibiting dependence on
target test statistics. The remaining difference
is larger on FD than on the activity
recognition datasets.

\subsection{Alternative network architectures}

The architecture comparison evaluates the original
CNN, ResNet18 and TCN under the same standardisation
comparisons.

\begin{table}[htbp]
    \centering
    \caption{Deployment changes across available
    architecture and dataset combinations.
    Results report the change in macro-F1 when
    test statistics are replaced by
    source statistics at inference.}
    \label{tab:architecture_results}
    \small
    \begin{tabular}{llrr}
        \toprule
        Backbone & Dataset & DANN & CoTMix \\
        \midrule

        CNN & UCIHAR    & -8.1  & -12.7 \\
        CNN & HHAR      & -15.4 & -5.0  \\
        CNN & WISDM     & -11.5 & -11.3 \\
        CNN & FD        & -18.3 & -11.7 \\
        CNN & Sleep-EDF & +0.4  & +0.7  \\

        \midrule

        ResNet18 & UCIHAR    & -12.1 & -11.7 \\
        ResNet18 & HHAR      & -15.4 & -1.6  \\
        ResNet18 & WISDM     & -8.2  & -7.2  \\
        ResNet18 & FD        & -11.5 & -8.5  \\
        ResNet18 & Sleep-EDF & +0.7  & +1.9  \\

        \midrule

        TCN & UCIHAR & -10.1 & -12.8 \\
        TCN & HHAR   & -15.6 & -4.5  \\
        TCN & WISDM  & -11.3 & -6.7  \\

        \bottomrule
    \end{tabular}
\end{table}

Only architecture and dataset combinations
present in the available results are reported.

\subsection{Protocol-specific hyperparameter selection}

Each standardisation protocol receives the same
nine-setting hyperparameter grid. The selected
configuration maximises mean target macro-F1
independently for each protocol.

\begin{table}[htbp]
    \centering
    \caption{Results after protocol-specific
    hyperparameter selection using target labels.
    Deployment change evaluates the tuned
    benchmark-trained model with fixed source
    statistics.}
    \label{tab:retuning_results}
    \small
    \begin{tabular}{llrrr}
        \toprule
        Dataset & Method
        & Tuned benchmark
        & Tuned source
        & Deployment change \\
        \midrule
        UCIHAR & DANN   & 88.8 & 90.9 & -7.8  \\
        UCIHAR & CoTMix & 90.5 & 88.7 & -16.6 \\
        HHAR   & DANN   & 77.5 & 75.5 & -15.6 \\
        HHAR   & CoTMix & 84.6 & 82.2 & -6.8  \\
        WISDM  & DANN   & 60.0 & 57.8 & -9.9  \\
        WISDM  & CoTMix & 63.4 & 61.1 & -12.8 \\
        FD     & DANN   & 93.9 & 82.5 & -22.6 \\
        FD     & CoTMix & 78.5 & 73.7 & -24.2 \\
        \bottomrule
    \end{tabular}
\end{table}

\begin{table}[htbp]
    \centering
    \caption{Selected learning-rate and adaptation-loss
    multipliers. Each pair contains the learning-rate
    multiplier followed by the adaptation-loss
    multiplier.}
    \label{tab:retuning_settings}
    \small
    \begin{tabular}{llcc}
        \toprule
        Dataset & Method & Benchmark & Source \\
        \midrule
        UCIHAR & DANN   & $(0.5,3)$ & $(1,0.3)$ \\
        UCIHAR & CoTMix & $(2,1)$   & $(0.5,0.3)$ \\
        HHAR   & DANN   & $(0.5,1)$ & $(1,1)$ \\
        HHAR   & CoTMix & $(2,1)$   & $(2,1)$ \\
        WISDM  & DANN   & $(0.5,0.3)$ & $(1,1)$ \\
        WISDM  & CoTMix & $(1,3)$   & $(0.5,3)$ \\
        FD     & DANN   & $(2,0.3)$ & $(0.5,1)$ \\
        FD     & CoTMix & $(2,1)$   & $(0.5,1)$ \\
        \bottomrule
    \end{tabular}
\end{table}

Since target labels determine the selected settings,
these results represent an oracle sensitivity
comparison rather than an unsupervised
model-selection procedure.

\subsection{Additional source-free adaptation results}

Table~\ref{tab:sourcefree_additional} extends the
source-free comparison in
Section~\ref{sec:source_free_results}
to FD and Sleep-EDF.

\begin{table}[htbp]
    \centering
    \caption{Source-free adaptation on FD and
    Sleep-EDF. Each method is evaluated over
    five domain pairs and three seeds.
    The Source and Test columns evaluate the
    source model without adaptation.}
    \label{tab:sourcefree_additional}
    \small
    \begin{tabular}{llrrrr}
        \toprule
        Dataset & Method
        & Source & Test & Adapted
        & Deployment change \\
        \midrule

        FD & MAPU
        & 67.5 & 78.1 & 78.5 & -11.9 \\

        FD & SHOT
        & 72.1 & 79.4 & 91.7 & -16.9 \\

        FD & NRC
        & 72.1 & 79.4 & 78.7 & -15.9 \\

        FD & AaD
        & 72.1 & 79.4 & 80.9 & -12.3 \\

        FD & TemSR
        & 70.5 & 78.9 & 91.8 & -13.5 \\

        \midrule

        Sleep-EDF & MAPU
        & 56.0 & 56.7 & 63.5 & -2.1 \\

        Sleep-EDF & SHOT
        & 49.9 & 51.7 & 60.8 & -0.1 \\

        Sleep-EDF & NRC
        & 49.9 & 51.7 & 56.0 & -1.0 \\

        Sleep-EDF & AaD
        & 49.9 & 51.7 & 26.9 & +0.1 \\

        Sleep-EDF & TemSR
        & 52.6 & 54.2 & 64.8 & -0.5 \\

        \bottomrule
    \end{tabular}
\end{table}

The effect of replacing test statistics is smaller on Sleep-EDF than on FD. AaD on Sleep-EDF also scores poorly even under the benchmark protocol.

\subsection{Cross-device adaptation}

\begin{table}[htbp]
    \centering
    \caption{Cross-device HHAR results across 12
    ordered device pairs. Deployment and retraining
    columns report changes relative to the
    benchmark score.}
    \label{tab:cross_device_results}
    \small
    \begin{tabular}{lrrr}
        \toprule
        Method & Benchmark & Deployment & Retraining \\
        \midrule
        DANN       & 93.3 & -1.3 & +0.3 \\
        Deep CORAL & 91.9 & -1.4 & +0.3 \\
        CoTMix     & 93.0 & -0.1 & +0.4 \\
        \midrule
        Pooled change & -- & -0.9 & +0.3 \\
        \bottomrule
    \end{tabular}
\end{table}

The source-only classifier achieves 89.0 macro-F1
using source statistics and 90.6 using
target test statistics. Training with the L2
augmentation setting produces a score of 92.7.

The smaller deployment changes in this setting
indicate that the cross-subject results do not
extend uniformly to differences between phone
models.

\subsection{Data underlying the main figures}

These tables give the values underlying the main figures. Differences are means of per-pair differences, so they can differ by 0.1 from the difference of the rounded means.

\begin{table}[htbp]
    \centering
    \caption{Effect of test statistics on source-only
    classification. Scores are mean macro-F1 with standard
    errors across domain pairs. Differences are reported
    with 95\% confidence intervals. An asterisk pair
    ($^{**}$) denotes $p<0.05$ after Holm's correction
    across the four datasets.}
    \label{tab:source_only_results}
    \small
    \begin{tabular}{lcccc}
        \toprule
        Dataset & Pairs & Source stats. & Test stats.
        & Difference [95\% CI] \\
        \midrule
        UCIHAR & 30
        & $71.6 \pm 3.9$
        & $83.0 \pm 2.9$
        & $+11.3$ [$6.2,16.5$]$^{**}$ \\

        HHAR & 30
        & $43.3 \pm 4.3$
        & $58.3 \pm 3.9$
        & $+15.0$ [$9.7,20.3$]$^{**}$ \\

        WISDM & 30
        & $43.2 \pm 2.4$
        & $48.0 \pm 2.8$
        & $+4.8$ [$-0.6,10.3$] \\

        FD & 12
        & $65.4 \pm 8.1$
        & $74.8 \pm 5.9$
        & $+9.3$ [$2.8,15.9$]$^{**}$ \\
        \bottomrule
    \end{tabular}
\end{table}

\begin{table}[htbp]
    \centering
    \caption{Percentage of each adaptation method's gain
    over no adaptation with source statistics accounted for by
    target standardisation alone. The ratio is defined
    in Equation~\ref{eq:gain_share}.}
    \label{tab:gain_share}
    \small
    \begin{tabular}{lrrrr}
        \toprule
        Dataset & DANN & Deep CORAL & CDAN & DIRT-T \\
        \midrule
        UCIHAR & 66\% & 70\% & 62\% & 63\% \\
        HHAR   & 49\% & 57\% & 48\% & 44\% \\
        WISDM  & 39\% & 53\% & 92\% & 33\% \\
        FD     & 40\% & 46\% & 38\% & 39\% \\
        \bottomrule
    \end{tabular}
\end{table}

\begin{table}[htbp]
    \centering
    \caption{Change in macro-F1 when benchmark-trained
    models are evaluated using source statistics
    instead of test statistics. The pooled
    comparison averages the four method differences
    within each domain pair before statistical
    testing. Pooled differences are reported with
    95\% confidence intervals. All four pooled
    differences satisfy $p<0.05$ after Holm's
    correction across datasets.}
    \label{tab:deployment_loss}
    \small
    \begin{tabular}{lrrrr}
        \toprule
        Dataset & DANN & Deep CORAL & CDAN & DIRT-T \\
        \midrule
        UCIHAR & $-7.7$  & $-9.7$  & $-8.4$  & $-5.9$ \\
        HHAR   & $-15.9$ & $-18.5$ & $-16.1$ & $-5.4$ \\
        WISDM  & $-9.5$  & $-7.2$  & $-4.8$  & $-2.9$ \\
        FD     & $-19.1$ & $-17.6$ & $-17.3$ & $-5.3$ \\
        \bottomrule
    \end{tabular}

    \vspace{6pt}

    \begin{tabular}{lcc}
        \toprule
        Dataset & Pooled difference & 95\% CI \\
        \midrule
        UCIHAR & $-7.9$  & $[-11.7,-4.1]$ \\
        HHAR   & $-14.0$ & $[-18.3,-9.6]$ \\
        WISDM  & $-6.1$  & $[-10.2,-2.0]$ \\
        FD     & $-14.8$ & $[-24.6,-5.1]$ \\
        \bottomrule
    \end{tabular}
\end{table}

\begin{table}[htbp]
    \centering
    \caption{Source-free adaptation results on UCIHAR.
    The first two score columns evaluate the pretrained
    source model without adaptation. The third column
    reports the adapted model under the benchmark
    protocol. The final column reports its change
    in performance when evaluated with fixed source
    statistics.}
    \label{tab:source_free_results}
    \small
    \begin{tabular}{lrrrr}
        \toprule
        & \multicolumn{2}{c}{Source-only model}
        & Adapted & Deployment \\
        \cmidrule(lr){2-3}
        Method & Source stats. & Test stats.
        & benchmark & change \\
        \midrule
        MAPU & 68.7 & 85.4 & 87.9 & $-8.1$ \\
        SHOT & 65.3 & 85.1 & 91.3 & $-14.1$ \\
        TemSR & 58.6 & 86.1 & 90.1 & $-17.5$ \\
        NRC & 61.7 & 84.2 & 86.9 & $-16.5$ \\
        AaD & 61.7 & 84.2 & 86.2 & $-13.8$ \\
        \bottomrule
    \end{tabular}
\end{table}

\begin{table}[htbp]
    \centering
    \caption{Classification performance under three
    inference protocols. Calibration uses statistics
    estimated from the unlabelled target training split.
    Each row compares the same trained classifier
    under different inference statistics. Scores are
    mean macro-F1 over domain pairs and five seeds.}
    \label{tab:calibration_results}
    \small
    \begin{tabular}{lccc ccc}
        \toprule
        & \multicolumn{3}{c}{Source-only classifier}
        & \multicolumn{3}{c}{DANN} \\
        \cmidrule(lr){2-4}
        \cmidrule(lr){5-7}
        Dataset
        & Source & Test & Cal.
        & Source & Test & Cal. \\
        \midrule
        UCIHAR & 71.6 & 83.0 & 82.9
               & 81.1 & 88.8 & 89.2 \\
        HHAR   & 43.3 & 58.3 & 58.2
               & 58.3 & 74.2 & 74.2 \\
        WISDM  & 43.2 & 48.0 & 47.6
               & 45.9 & 55.4 & 55.0 \\
        FD     & 65.4 & 74.8 & 74.7
               & 69.8 & 88.8 & 89.0 \\
        \bottomrule
    \end{tabular}
\end{table}

\FloatBarrier
\subsection{Further comparisons without complete test statistics}
The following tables report retraining with source statistics, offset augmentation, per-window standardisation and limited-statistics comparisons discussed in Section~\ref{sec:alternatives}.

\begin{table}[htbp]
    \centering
    \caption{Change in macro-F1 relative to the benchmark
    protocol, pooled across DANN, Deep CORAL, CDAN and
    DIRT-T. The first column changes only the inference
    statistics, whereas the second also changes the
    training protocol. Intervals are 95\% confidence
    intervals over domain pairs. Asterisks denote
    $p<0.05$ before ($^{*}$) and after ($^{**}$)
    Holm's correction across datasets within each
    comparison.}
    \label{tab:source_retraining}
    \small
    \begin{tabular}{lcc}
        \toprule
        Dataset & Inference change & Retraining \\
        \midrule
        UCIHAR
        & $-7.9$ [$-11.7,-4.1$]$^{**}$
        & $0.0$ [$-2.1,2.0$] \\

        HHAR
        & $-14.0$ [$-18.3,-9.6$]$^{**}$
        & $-3.3$ [$-4.8,-1.7$]$^{**}$ \\

        WISDM
        & $-6.1$ [$-10.2,-2.0$]$^{**}$
        & $-1.5$ [$-3.4,0.4$] \\

        FD
        & $-14.8$ [$-24.6,-5.1$]$^{**}$
        & $-6.6$ [$-13.6,0.4$]$^{*}$ \\
        \bottomrule
    \end{tabular}
\end{table}

\begin{table}[htbp]
    \centering
    \caption{Source-only classification with fixed source
    statistics, test statistics and training-time
    offset augmentation. The augmented classifiers use
    source statistics at inference. Differences
    compare offset augmentation with target test
    standardisation and include 95\% confidence
    intervals over domain pairs. Double asterisks
    denote $p<0.05$ after Holm's correction.}
    \label{tab:source_augmentation}
    \small
    \begin{tabular}{lcccc}
        \toprule
        Dataset & Source & Test & Shift aug.
        & Difference [95\% CI] \\
        \midrule
        UCIHAR & 71.6 & 83.0 & 78.7
        & $-4.3$ [$-9.9,1.3$] \\

        HHAR & 43.3 & 58.3 & 64.8
        & $+6.5$ [$2.2,10.7$]$^{**}$ \\

        WISDM & 43.2 & 48.0 & 55.9
        & $+7.9$ [$3.1,12.7$]$^{**}$ \\

        FD & 65.4 & 74.8 & 69.0
        & $-5.8$ [$-13.6,2.1$] \\
        \bottomrule
    \end{tabular}
\end{table}

\begin{table}[htbp]
    \centering
    \caption{Source-only classification under fixed source
    statistics, per-window mean subtraction and per-window
    standardisation. Training and inference use the same
    preprocessing protocol. Results use the original
    10 domain pairs and three seeds per dataset.}
    \label{tab:window_standardisation}
    \small
    \begin{tabular}{lccc}
        \toprule
        Dataset & Source & Window mean & Window std. \\
        \midrule
        UCIHAR    & 67.1 & 66.6 & 80.2 \\
        HHAR      & 45.1 & 61.0 & 65.7 \\
        WISDM     & 46.4 & 43.9 & 44.7 \\
        FD        & 70.5 & 75.0 & 64.4 \\
        Sleep-EDF & 56.8 & 58.1 & 53.8 \\
        \bottomrule
    \end{tabular}
\end{table}

\begin{table}[htbp]
    \centering
    \caption{Source-only classification using target
    statistics estimated from limited samples.
    The final column restricts the estimation samples
    to a single class. Results use the original
    benchmark domain pairs.}
    \label{tab:limited_calibration}
    \small
    \begin{tabular}{lrrrr}
        \toprule
        Dataset & 4 windows & 16 windows
        & 64 windows & Single class \\
        \midrule
        UCIHAR & 72.1 & 81.6 & 83.6 & 49.2 \\
        HHAR   & 54.1 & 60.4 & 63.3 & 40.4 \\
        WISDM  & 48.7 & 50.9 & 52.1 & 41.6 \\
        FD     & 77.5 & 77.4 & 78.7 & 72.4 \\
        \bottomrule
    \end{tabular}
\end{table}

\FloatBarrier
\section{Additional test-time adaptation results}
\label{app:tta_results}

\subsection{Effect of test batch size}

Batch size determines how many target windows
are available for each adaptation update.
Table~\ref{tab:batch_size_results} compares BN, running standardisation and ACCUP under class-sorted test streams
using batch sizes of 1, 16 and 64.

\begin{table}[htbp]
    \centering
    \caption{Mean macro-F1 under different batch sizes
    for class-sorted target test streams. Source models
    use source statistics without augmentation.
    A dash denotes a batch-size-one condition omitted
    for test-time batch normalisation.}
    \label{tab:batch_size_results}
    \small
    \begin{tabular}{llrrrrr}
        \toprule
        Method & Batch & UCIHAR & HHAR
        & WISDM & FD & Sleep-EDF \\
        \midrule

        No adaptation & --
        & 68.0 & 44.7 & 46.2 & 70.3 & 57.8 \\

        BN & 1
        & -- & -- & -- & -- & -- \\

        BN & 16
        & 39.2 & 24.2 & 40.1 & 33.7 & 19.8 \\

        BN & 64
        & 77.3 & 32.7 & 51.4 & 42.6 & 26.1 \\

        \midrule

        \texttt{sstd} & 16
        & 80.8 & 56.8 & 51.1 & 75.8 & 56.3 \\

        \texttt{sstd} & 64
        & 82.4 & 57.0 & 52.0 & 75.9 & 56.0 \\

        \midrule

        ACCUP & 1
        & 69.8 & 47.3 & 46.2 & 70.5 & 61.0 \\

        ACCUP & 16
        & 73.5 & 48.6 & 48.7 & 46.0 & 63.5 \\

        ACCUP & 64
        & 73.0 & 54.0 & 47.9 & 61.2 & 61.7 \\

        \bottomrule
    \end{tabular}
\end{table}

Increasing the batch size reduces the loss
associated with test-time batch normalisation
on some datasets. It does not recover the
non-adaptive scores on HHAR, FD or Sleep-EDF
under class-sorted ordering.

\subsection{Dirichlet-based class correlation}

Dirichlet-based ordering produces clumps of classes while allowing several classes within a temporal segment.

\begin{table}[htbp]
    \centering
    \caption{Test-time adaptation under Dirichlet-based
    class correlation with $\alpha=0.1$.
    Results use target test streams, batch size
    16, 10 domain pairs and five seeds.}
    \label{tab:dirichlet_results}
    \small
    \begin{tabular}{lrrrrr}
        \toprule
        Method & UCIHAR & HHAR & WISDM & FD & Sleep-EDF \\
        \midrule
        No adaptation
        & 68.0 & 44.7 & 46.2 & 70.3 & 57.8 \\

        BN
        & 74.7 & 46.7 & 50.2 & 54.5 & 36.0 \\

        TENT
        & 74.7 & 46.6 & 50.2 & 54.1 & 35.2 \\

        SAR
        & 72.8 & 45.7 & 49.1 & 53.4 & 35.5 \\

        UnMix-TNS
        & 67.7 & 46.7 & 45.6 & 70.3 & 47.1 \\

        NOTE-IABN
        & 78.7 & 55.5 & 53.4 & 71.1 & 52.3 \\

        RoTTA
        & 69.6 & 53.9 & 46.5 & 82.1 & 58.9 \\

        TRIBE
        & 73.4 & 60.2 & 47.8 & 88.1 & 58.3 \\

        ACCUP
        & 74.7 & 53.0 & 47.2 & 51.4 & 60.9 \\

        \texttt{sstd}
        & 82.9 & 60.9 & 52.3 & 76.9 & 56.8 \\
        \bottomrule
    \end{tabular}
\end{table}

The relative ordering of methods differs from
that obtained under fully class-sorted streams.
The results also show that complete separation
of classes is not necessary for test-time BN
to perform below a classifier without adaptation.

\subsection{Effect of source training on batch normalisation}

Table~\ref{tab:bn_training_interaction}
reports the effect of test-time batch
normalisation on models trained under
different source standardisation settings.

\begin{table}[htbp]
    \centering
    \caption{Change in macro-F1 from test-time batch
    normalisation relative to no adaptation. These comparisons use three seeds
    and batch size 16. Dirichlet rows use $\alpha=0.1$.
    Single and double asterisks indicate $p<0.05$ before
    and after Holm's correction, respectively.}
    \label{tab:bn_training_interaction}
    \scriptsize
    \setlength{\tabcolsep}{3pt}
    \begin{tabular}{llrrrrr}
        \toprule
        Model & Order & UCIHAR & HHAR
        & WISDM & FD & Sleep-EDF \\
        \midrule

        Plain & Sorted
        & $-27.8^{**}$ & $-21.6^{**}$
        & $-7.2$ & $-36.4^{**}$ & $-36.9^{**}$ \\

        Shift & Sorted
        & $-46.5^{**}$ & $-41.9^{**}$
        & $-12.6^{**}$ & $-38.8^{**}$ & $-37.9^{**}$ \\

        DANN & Sorted
        & $-46.1^{**}$ & $-46.9^{**}$
        & $-18.9^{**}$ & $-49.5^{**}$ & $-39.5^{**}$ \\

        Plain & Dirichlet
        & $+7.1$ & $+0.4$ & $+2.9$ & $-20.0^{*}$ & $-20.7^{**}$ \\

        Shift & Dirichlet
        & $-11.5^{**}$ & $-16.5^{**}$
        & $+0.4$ & $-23.2^{**}$ & $-20.1^{**}$ \\

        DANN & Dirichlet
        & $-10.2^{**}$ & $-20.7^{**}$
        & $-8.1^{**}$ & $-32.5^{**}$ & $-22.8^{**}$ \\

        \bottomrule
    \end{tabular}
\end{table}

The losses associated with test-time batch
normalisation also occur when the classifier
is trained with offset augmentation or
domain adaptation using source statistics.

\subsection{Class-balanced correction results}

The initial class-balanced correction experiments
use three seeds and the original 10 domain
pairs. Table~\ref{tab:class_balanced_additional}
reports the differences relative to running standardisation.

\begin{table}[htbp]
    \centering
    \caption{Change in macro-F1 relative to
    \texttt{sstd} under class-sorted streams
    with batch size 16. Single and double
    asterisks indicate $p<0.05$ before and
    after Holm's correction, respectively.}
    \label{tab:class_balanced_additional}
    \small
    \begin{tabular}{lrrrrr}
        \toprule
        Rule & UCIHAR & HHAR & WISDM & FD & Sleep-EDF \\
        \midrule

        \texttt{cbstd}
        & -4.9 & +0.7 & -2.1 & +1.0 & -1.9 \\

        \texttt{cbstd\_dec}
        & -1.6 & $+3.4^{**}$ & -1.4 & +0.7 & -0.8 \\

        Label oracle
        & $+1.9^{*}$ & $+9.4^{**}$ & +0.7
        & $+2.1^{*}$ & +1.6 \\

        \bottomrule
    \end{tabular}
\end{table}

The prediction-based correction passes the paired Holm-adjusted test at $p<0.05$ only on HHAR.

\subsection{Additional ACCUP reimplementation checks}

Table~\ref{tab:accup_port_check} reports the
small FD comparison conducted to examine
the sensitivity of the reimplementation
to input standardisation.

\begin{table}[htbp]
    \centering
    \caption{ACCUP reimplementation check on three FD
    domain pairs using one seed and batch size 32.
    Results are mean macro-F1.}
    \label{tab:accup_port_check}
    \small
    \begin{tabular}{llrrr}
        \toprule
        Statistics & Ordering & No adapt. & TENT & ACCUP \\
        \midrule

        Target test & Shuffled
        & 57.6 & 89.0 & 61.4 \\

        Target test & Sorted
        & 57.6 & 42.5 & 58.3 \\

        Source & Shuffled
        & 39.8 & 89.0 & 35.5 \\

        Source & Sorted
        & 39.8 & 42.5 & 35.3 \\

        \bottomrule
    \end{tabular}
\end{table}

These three-pair, one-seed checks describe the independent reimplementation only. They do not identify the preprocessing used for the published ACCUP scores.

\subsection{Data underlying the main figures}

These tables give the values underlying the main figures. Differences are means of per-pair differences, so they can differ by 0.1 from the difference of the rounded means.

\begin{table}[htbp]
    \centering
    \caption{Effect of sample ordering on test-time
    adaptation. Results are mean macro-F1 over 10
    domain pairs and five seeds, using the target test
    split and a batch size of 16. The source models
    are trained without augmentation.}
    \label{tab:stream_order_results}
    \small
    \begin{tabular}{lccccc}
        \toprule
        & No adapt.
        & \multicolumn{2}{c}{Shuffled}
        & \multicolumn{2}{c}{Class-sorted} \\
        \cmidrule(lr){3-4}
        \cmidrule(lr){5-6}
        Dataset & & BN & TENT & BN & TENT \\
        \midrule
        UCIHAR    & 68.0 & 86.4 & 86.5 & 39.2 & 39.2 \\
        HHAR      & 44.7 & 67.1 & 67.2 & 24.2 & 23.9 \\
        WISDM     & 46.2 & 54.8 & 54.6 & 40.1 & 40.1 \\
        FD        & 70.3 & 91.8 & 92.2 & 33.7 & 33.4 \\
        Sleep-EDF & 57.8 & 60.0 & 59.9 & 19.8 & 19.1 \\
        \bottomrule
    \end{tabular}
\end{table}

\begin{table}[htbp]
    \centering
    \caption{Test-time adaptation under class-sorted
    streams using source input statistics.
    Results are mean macro-F1 over 10 domain pairs
    and five seeds, with a batch size of 16.
    NOTE-IABN uses a source classifier trained with
    instance-aware batch normalisation.
    Bold values indicate the highest mean score
    within each dataset, without implying statistical
    superiority.}
    \label{tab:published_tta}
    \small
    \setlength{\tabcolsep}{5pt}
    \begin{tabular}{lrrrrr}
        \toprule
        Method & UCIHAR & HHAR & WISDM & FD & Sleep-EDF \\
        \midrule
        No adaptation
        & 68.0 & 44.7 & 46.2 & 70.3 & 57.8 \\

        Test-time BN
        & 39.2 & 24.2 & 40.1 & 33.7 & 19.8 \\

        TENT
        & 39.2 & 23.9 & 40.1 & 33.4 & 19.1 \\

        SAR
        & 37.2 & 23.4 & 39.2 & 33.2 & 19.4 \\

        \midrule
        UnMix-TNS
        & 67.7 & 46.4 & 45.7 & 70.0 & 47.2 \\

        NOTE (test-time swap)
        & 68.3 & 46.3 & 34.6 & 41.9 & 28.8 \\

        NOTE-IABN
        & 78.7 & 55.5 & \textbf{53.5} & 71.1 & 52.3 \\

        RoTTA
        & 70.0 & 52.8 & 46.9 & 79.9 & 63.0 \\

        TRIBE
        & 73.1 & \textbf{57.4} & 48.4
        & \textbf{83.4} & 57.3 \\

        ACCUP
        & 73.5 & 48.6 & 48.7 & 46.0 & \textbf{63.5} \\

        \midrule
        Running standardisation (\texttt{sstd})
        & \textbf{80.8} & 56.8 & 51.1 & 75.8 & 56.3 \\
        \bottomrule
    \end{tabular}
\end{table}

\begin{table}[htbp]
    \centering
    \caption{Selected adaptation methods under longer
    class-sorted streams. The stream contains both
    target training and test windows, but only test
    windows contribute to macro-F1. Results use
    10 domain pairs, five seeds and a batch size
    of 16.}
    \label{tab:long_stream}
    \small
    \begin{tabular}{lrrrrr}
        \toprule
        Method & UCIHAR & HHAR & WISDM & FD & Sleep-EDF \\
        \midrule
        No adaptation
        & 67.7 & 44.5 & 45.5 & 70.0 & 57.4 \\

        RoTTA
        & 74.1 & 58.6 & 47.7 & 84.7 & 57.1 \\

        TRIBE
        & 78.1 & 58.7 & 49.2 & 69.7 & 44.4 \\

        ACCUP
        & 73.5 & 34.8 & 44.2 & 42.2 & 56.2 \\

        \texttt{sstd}
        & 76.8 & 55.1 & 51.0 & 75.3 & 55.2 \\
        \bottomrule
    \end{tabular}
\end{table}

\FloatBarrier
\subsection{Five-seed class-balanced comparison and ACCUP differences}
The five-seed stream comparison is separate from the initial three-seed result in Table~\ref{tab:class_balanced_additional}. In the five-seed class-sorted short-stream experiment with batch size 16, the oracle variant changes macro-F1 relative to running standardisation by $+2.6$, $+8.5$, $+0.2$, $+2.1$ and $+2.2$ points on UCIHAR, HHAR, WISDM, FD and Sleep-EDF, respectively.

\begin{table}[htbp]
    \centering
    \caption{Change in macro-F1 obtained by the ACCUP
    reimplementation relative to no adaptation. Both conditions use fixed source
    input statistics and a batch size of 16.
    Double asterisks denote $p<0.05$ after Holm's
    correction across datasets within each stream
    condition.}
    \label{tab:accup_results}
    \small
    \begin{tabular}{lrrr}
        \toprule
        Dataset
        & Shuffled test
        & Sorted test
        & Sorted long \\
        \midrule
        UCIHAR
        & $+6.0^{**}$ & $+5.5$ & $+5.8$ \\

        HHAR
        & $+10.5^{**}$ & $+3.9$ & $-9.8$ \\

        WISDM
        & $+2.8^{**}$ & $+2.5$ & $-1.3$ \\

        FD
        & $-11.6^{**}$ & $-24.3^{**}$ & $-27.8^{**}$ \\

        Sleep-EDF
        & $+3.4$ & $+5.7$ & $-1.2$ \\
        \bottomrule
    \end{tabular}
\end{table}

\FloatBarrier
\section{Statistical analysis}
\label{app:statistics}

Scores are averaged over seeds within each domain pair, then over pairs. Differences use two-sided paired sign-flip tests (all $2^N$ sign assignments for $N\leq12$ pairs; 20,000 random assignments otherwise) and 95\% $t$-intervals over pairs. Holm's correction accounts for multiple tests \citep{holm1979multiple}. The pooled Part 8 tests use correction across datasets, whereas individual-method Part 8 tests use the sets of tests within each dataset. Stream comparisons use correction across datasets for the corresponding method and stream condition. Pooled tests first average the method differences within each pair. Pairs that share subjects are not independent, so the intervals describe uncertainty across the evaluated pairs rather than independent draws from a population.

A non-significant difference does not establish statistical equivalence between two protocols.

\FloatBarrier
\section{Reproducibility}
\label{app:reproducibility}

\subsection{Third-party implementations}

Table~\ref{tab:repository_versions} lists the third-party
implementations used in the primary adaptation experiments.

\begin{table}[htbp]
    \centering
    \caption{Third-party implementations used in the
    adaptation experiments.}
    \label{tab:repository_versions}
    \small
    \begin{tabular}{ll}
        \toprule
        Implementation & Reference \\
        \midrule
        AdaTime & \citep{ragab2023adatime} \\
        MAPU & \citep{ragab2023mapu} \\
        TemSR & \citep{wang2024temsr} \\
        \bottomrule
    \end{tabular}
\end{table}

The experiment runners control the preprocessing and evaluation
conditions using the third-party implementations without modifying their source code. The revisions used are AdaTime \texttt{2d9be6b}, MAPU\_SFDA\_TS \texttt{97e0993}, and TemSR \texttt{21e1433}. The reproduction archive is available at \url{https://github.com/Simhaatt/domain-adaption/releases/tag/v1.0.0}.

\subsection{Experimental software}

Table~\ref{tab:reproducibility_files} lists
the scripts associated with the main
experimental components.

\begin{table}[htbp]
    \centering
    \caption{Experimental and analysis scripts.}
    \label{tab:reproducibility_files}
    \small
    \begin{tabular}{p{0.48\linewidth}p{0.43\linewidth}}
        \toprule
        File & Purpose \\
        \midrule

        \texttt{runner2.py}
        & Source-only and UDA experiments \\

        \texttt{sf\_runner.py}
        & Source-free adaptation experiments \\

        \texttt{tta.py}
        & Input correction and simple test-time rules \\

        \texttt{tta\_baselines.py}
        & Published test-time adaptation implementations \\

        \texttt{winnorm.py}
        & Window-level standardisation \\

        \texttt{data\_tools/rebuild\_hhar.py}
        & HHAR reconstruction \\

        \texttt{data\_tools/rebuild\_wisdm.py}
        & WISDM reconstruction \\

        \texttt{data\_tools/build\_hhar\_device.py}
        & Cross-device dataset construction \\

        \texttt{parts.py}
        & Experiment configurations \\

        \texttt{run\_part.py}
        & Execution of experiments \\

        \path{analysis/paper_figures.py}
        & Generation of Figures 2--8 from the result tables \\
        \path{analysis/analysis2.py}, \path{analysis/phase1_gate.py},
        \path{analysis/part7_streams.py}, \path{analysis/part8_analysis.py}, \path{analysis/part9_accup.py}
        & Statistical analyses and result tables \\
        \path{scripts/reproduce_tables.py}, \path{scripts/check_against_expected.py}
        & Regeneration and verification of tables \\
        \path{checks/accup_port_check.py}
        & ACCUP reproduction check \\
        \path{data_tools/verify_data.py}
        & Data hash verification \\

        \bottomrule
    \end{tabular}
\end{table}

The third-party repository setup is managed
through the script
\texttt{scripts/setup\_third\_party.py}.

The following commands regenerate the numerical outputs from the archived raw results, without retraining the models:
\begin{verbatim}
pip install -r requirements-analysis.txt
python scripts/reproduce_tables.py outputs
python scripts/check_against_expected.py --out outputs
python analysis/paper_figures.py --tables outputs --out outputs/paper_figures
\end{verbatim}
The repository's \path{REPRODUCE.md} provides the retraining and data-verification commands.

\subsection{Computational resources}

The experiments are conducted using Kaggle
GPU sessions with two NVIDIA T4 GPUs per
session. Experiments are divided
across random seeds and support resumption
from saved results.

The experimental runs include approximately
19,700 trained models across the evaluated
datasets, methods, architectures, domain
pairs and preprocessing configurations.

\subsection{Result files}

Table~\ref{tab:result_files} maps each comparison to its result file.

\begin{table}[htbp]
    \centering
    \caption{Result files supporting the principal
    experimental comparisons.}
    \label{tab:result_files}
    \small
    \begin{tabular}{p{0.50\linewidth}p{0.41\linewidth}}
        \toprule
        Result file & Contents \\
        \midrule

        \path{expected/part8/P8_no_adaptation.csv}
        & Source-only comparisons on 30 pairs (12 for FD) \\

        \path{expected/part8/P8_methods.csv}
        & Adaptation comparisons on 30 pairs (12 for FD) \\

        \path{expected/part8/P8_pooled.csv}
        & Pooled deployment and training changes \\

        \path{expected/part8/P8_gain_share.csv}
        & Contribution of target standardisation \\

        \path{expected/run2/F_sourcefree.csv}
        & Source-free adaptation results \\

        \path{expected/run2/E_streams.csv}
        & Simple adaptation rules under stream ordering \\

        \path{expected/run2/G_limited_target.csv}
        & Limited target statistics comparisons \\

        \path{expected/part7_9/part7_summary.csv}
        & Published stream adaptation comparisons \\

        \path{expected/part7_9/part9_accup.csv}
        & ACCUP reimplementation comparisons \\

        \path{expected/figures/fig7_calibration.csv}
        & Calibration comparisons \\

        \bottomrule
    \end{tabular}
\end{table}

\subsection{Implementation checks}

The available checks compare reconstructed data and repeated model-training results.

The HHAR reconstruction reproduces the
distributed subject files after reapplying
subject-level standardisation, within a
maximum absolute difference of
$3\times10^{-7}$.

The WISDM reconstruction reproduces the
distributed files exactly for 17 of the
19 evaluated subjects.

Part 9 retrained the stream-experiment models and reproduced their scores exactly (mean absolute difference 0.00 macro-F1 over 10,000 rows). The script \path{data_tools/verify_data.py} checks all 166 data files against a manifest of content hashes.

The ACCUP reimplementation is also evaluated
under the restricted reproduction conditions
described in Section~\ref{sec:accup_results}
and Appendix~\ref{app:tta_results}.

\end{document}